\documentclass{article}
\ifdefined\pdfminorversion\pdfminorversion=7\fi
\usepackage{microtype}
\usepackage{graphicx}
\usepackage{booktabs}
\usepackage[hyperfootnotes=false]{hyperref}

  \usepackage[preprint]{icml2027}

\usepackage{amsmath,amssymb,mathtools}
\usepackage{multirow,array,tabularx}
\usepackage[hypcap=false]{caption}
\usepackage{placeins}
\graphicspath{{Figures/}}
\newcolumntype{C}[1]{>{\centering\arraybackslash}p{#1}}
\newcolumntype{M}[1]{>{\centering\arraybackslash}m{#1}}

\newcommand{\datasetrotlabel}[1]{\raisebox{-0.60ex}[0pt][0pt]{\rotatebox[origin=c]{90}{\makebox[0pt][c]{#1}}}}
\newcommand{\zerowidthrotlabel}[1]{\datasetrotlabel{#1}}
\icmltitlerunning{Rethinking Historical Exogenous Sequence Encoding}
\renewcommand{\today}{December 28, 2026}
\begin{document}
\twocolumn[
\icmltitle{Rethinking Historical Exogenous Sequence Encoding for Time Series Forecasting with Known Future Exogenous Variables}
\begin{icmlauthorlist}
\icmlauthor{Chenhao Shi}{bjtu,erc}
\icmlauthor{Chun Zhang}{bjtu,erc}
\icmlauthor{Guozhen Zhang}{tsinghua}
\icmlauthor{Wenhao Zhang}{bjtu,erc}
\icmlauthor{Shaoxiong Pang}{bjtu,erc}
\icmlauthor{Yuhan Wu}{zstu}
\icmlauthor{Wenwei Wang}{ant}
\icmlauthor{Qingsong Wen}{squirrel}
\end{icmlauthorlist}
\icmlaffiliation{bjtu}{School of Computer Science and Technology, Beijing Jiaotong University, Beijing, China}
\icmlaffiliation{erc}{Engineering Research Center of Network Management Technology for High-Speed Railway of Ministry of Education, Beijing Jiaotong University, Beijing, China}
\icmlaffiliation{tsinghua}{Department of Electronic Engineering, Tsinghua University, Beijing, China}
\icmlaffiliation{zstu}{School of Computer Science and Technology, Zhejiang Sci-Tech University, Hangzhou, China}
\icmlaffiliation{ant}{Ant Group, Hangzhou, China}
\icmlaffiliation{squirrel}{Squirrel Ai Learning, Bellevue, USA}
\icmlcorrespondingauthor{Chun Zhang}{chzhang1@bjtu.edu.cn}
\icmlkeywords{Time series forecasting, exogenous variables, selective conditioning}
\vskip 0.3in
]
\printAffiliationsAndNotice{}

\hypersetup{pdfsubject={Time series forecasting with known future exogenous variables; preprint}}

\begin{abstract}
In time series forecasting with exogenous variables (TSF-X), many models encode full covariate histories even when future covariates are known or reliably estimated, although target history may already reflect past exogenous effects. We propose the \emph{Selective Conditioning Principle}, which prioritizes target history and reliable future covariates. Our two-stage model, \textbf{FERN} (\underline{F}uture \underline{E}xogenous \underline{R}esidual \underline{N}etwork), excludes full covariate histories from trainable feature extraction and retains only their detached scale statistics for alignment. Its global-local future exogenous response module (GL-FER) models interactions among future covariates across the forecast window and adjusts the response at each step using the target-history forecast. FERN combines this response with the target-history forecast into a base forecast and then calibrates it with a residual conditioned on future covariates. Across 12 TSF-X datasets, FERN achieves the best overall forecasting accuracy among ten methods. Further analysis shows that encoding past covariate trajectories reduces FERN's mean squared error more often at ultra-short horizons than at longer ones. Code will be open-sourced upon acceptance.
\end{abstract}

\begin{figure}[!t]
    \centering
    \includegraphics[width=\linewidth]{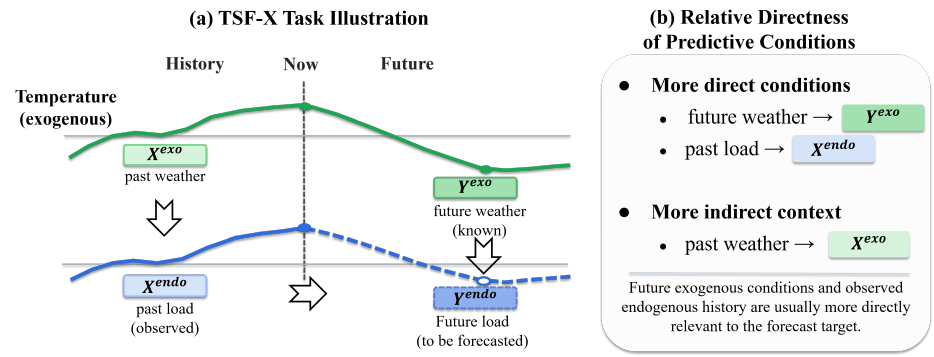}
    \caption{TSF-X task setting and relative directness of predictive conditions. (a) $X^{endo}$ and $X^{exo}$ denote the historical target and exogenous series, $Y^{exo}$ denotes known future conditions, and $Y^{endo}$ denotes the forecast target. (b) Future weather and observed load history provide more direct conditions for forecasting future load, whereas past weather provides more indirect context.}
    \label{fig:task-setting}
\end{figure}

\section{Introduction}
Time series forecasting underpins decision-making across power dispatch \cite{wpmixer2025,metaeformer2025,adaptive2026}, traffic management \cite{cao2025stdn,he2025stmamba,an2025traffic}, financial analysis \cite{fan2024stockmixer,zhang2025mlf,zhu2025mggal}, and retail operations \cite{li2025pcan,retail2025grid,retail2025fashion}. Figure~\ref{fig:task-setting}(a) illustrates that real systems rarely evolve in isolation: exogenous variables such as weather and holidays also shape future outcomes, making time series forecasting with exogenous variables (TSF-X) essential for improving predictive accuracy \cite{olivares2023,wang2024timexer,tayal2024exotst,crosslinear2025}. When future-window conditions such as planned schedules and short-term weather forecasts are known in advance or can be reliably estimated at prediction time \cite{lim2021,das2023,gcgnet2026,dag2025}, we refer to them as future exogenous variables. Let $X^{endo}$ and $X^{exo}$ denote the historical target and exogenous series, let $Y^{exo}$ denote the known future exogenous conditions, and let $Y^{endo}$ denote the forecast target. The goal is to predict $Y^{endo}$ from $X^{endo}$, $X^{exo}$, and $Y^{exo}$.

\begin{figure}[!t]
    \centering
    \includegraphics[width=\linewidth]{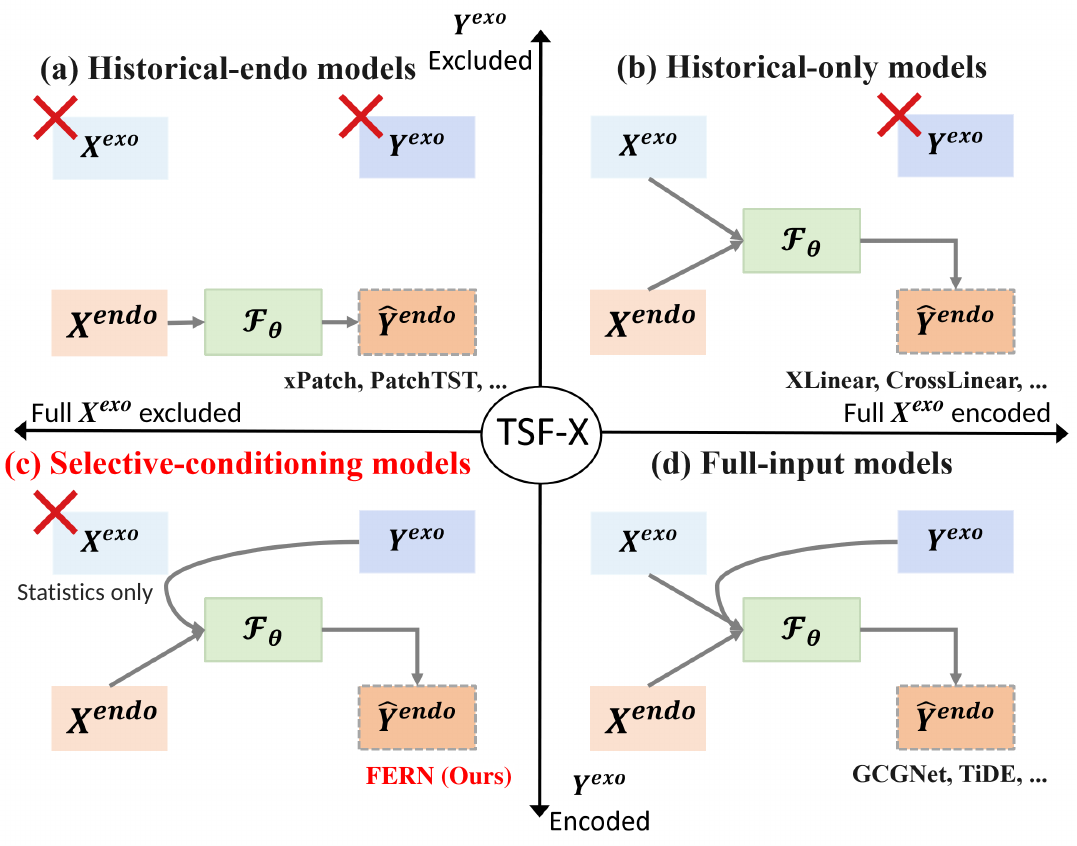}
    \caption{Exogenous-variable usage paradigms by whether full $X^{exo}$ and $Y^{exo}$ enter the trainable predictive path. (a) Historical-endo: only $X^{endo}$. (b) Historical-only: $X^{endo},X^{exo}$ but not $Y^{exo}$ \cite{crosslinear2025,xlinear2026}. (c) Selective conditioning: $X^{endo},Y^{exo}$, with no trainable full-$X^{exo}$ encoding; FERN keeps $X^{exo}$ only as detached statistics for normalization/scale alignment. (d) Full-input: all three inputs \cite{olivares2023,das2023,wang2024timexer}.}
    \label{fig:exog-paradigms}
\end{figure}

Under this setting, Figure~\ref{fig:exog-paradigms} organizes TSF-X methods by whether $X^{exo}$ and $Y^{exo}$ enter the trainable predictive path. Some use only historical endogenous variables (Figure~\ref{fig:exog-paradigms}(a)), while others encode historical but not future exogenous variables (Figure~\ref{fig:exog-paradigms}(b)) \cite{crosslinear2025,xlinear2026}. Several representative methods adopt the full-input paradigm (Figure~\ref{fig:exog-paradigms}(d)) \cite{lim2021,olivares2023,das2023,wang2024timexer}, feeding $X^{endo}$, $X^{exo}$, and $Y^{exo}$ into one model. This design accesses more external conditions but jointly encodes heterogeneous signals within a single architecture. When reliable future covariates are available, historical exogenous sequences may introduce redundant information, and generic fusion may weaken future conditioning. These concerns point to~two~core~issues.

\textbf{First, we revisit the role of full historical exogenous sequences.} Figure~\ref{fig:task-setting}(b) illustrates that future weather is aligned with the forecast window, while historical load captures the current system state. More generally, historical endogenous trajectories already capture the target system's response to past external factors, so part of the effect of $X^{exo}$ may be reflected in $X^{endo}$. \emph{Are full historical exogenous sequences necessary as deep predictive inputs when reliable future exogenous variables are known?}

\textbf{Second, we examine how future exogenous variables should shape the forecast.} Because $Y^{exo}$ is aligned with the forecast window, it enables both horizon-wide modeling of cross-covariate interactions and step-wise conditioning of each predicted target value. Existing methods typically encode $Y^{exo}$ jointly with $X^{endo}$ and $X^{exo}$ in a single forecasting architecture, mixing historical dynamics with future-conditioned responses and leaving the model exposed to spurious historical correlations.

To address both issues, we propose the \emph{Selective Conditioning Principle}: when future covariates are known or reliably estimated, models should prioritize target dynamics and forecast-window conditions, retaining past covariates as detached scale statistics unless full trajectories add predictive gain. We instantiate this principle in FERN (Figure~\ref{fig:exog-paradigms}(c)), a two-stage framework whose trainable path uses $X^{endo}$ and $Y^{exo}$ while $X^{exo}$ supplies only sample means and standard deviations for scale alignment. Stage~I pairs a target-history forecast with a global-local future exogenous response module (GL-FER) capturing horizon-wide covariate interactions and target-conditioned step-wise adjustments; Stage~II refines this base forecast with a future-conditioned residual in output space. Keeping full covariate histories out of trainable extraction and dedicating both stages to future conditioning limits historical interference, exploits the step-wise alignment of $Y^{exo}$ directly, and yields the best overall accuracy across 12 benchmarks and a day-ahead provincial load task. Our main contributions are:

\begin{itemize}
    \item \textbf{Selective Conditioning Principle.} We revisit default trainable encoding of full historical exogenous sequences, provide a sufficiency condition preserving full-input Bayes risk, and introduce the \emph{Selective \mbox{Conditioning Principle}}.
    \item \textbf{FERN architecture.} We propose a two-stage \emph{base-forecasting} and \emph{conditional-residual-calibration} framework that retains historical exogenous variables only as detached scale statistics.
    \item \textbf{GL-FER.} We design the global-local future exogenous response module (GL-FER) to combine horizon-wide cross-covariate interactions with target-conditioned step-wise adjustments.
    \item \textbf{Empirical findings.} FERN leads nine baselines overall on 12 public TSF-X benchmarks and achieves the lowest test MSE among six models on a day-ahead provincial load task; ablations and reliability--horizon analyses show that sample-level scale alignment lowers mean error, whereas encoding past covariate trajectories helps more often at ultra-short horizons.
\end{itemize}

\section{Related Work}

\subsection{Multivariate Time Series Forecasting}
Deep multivariate forecasting methods are commonly organized into channel-mixing and channel-independent designs. Channel-mixing models such as Crossformer \cite{zhang2023crossformer}, iTransformer \cite{liu2024itransformer}, PatchMLP \cite{tan2025patchmlp}, and TimeCAP \cite{timecap2026} capture cross-variable dependencies via attention or MLPs. Channel-independent models such as DLinear \cite{zeng2023}, PatchTST \cite{nie2023}, and xPatch \cite{stitsyuk2025xpatch} process each variable's history separately, while TimeMixer \cite{wang2024timemixer} mixes multiscale patterns under either configuration.

TimesNet \cite{wu2023timesnet} models 2D intra- and inter-period variations, ModernTCN \cite{luo2024moderntcn} uses large-kernel convolutions, and CycleNet \cite{lin2024cyclenet} explicitly captures periodic patterns. Although extended architectures such as TSMixer \cite{chen2023tsmixer} can incorporate future covariates, these backbones mainly target historical-sequence modeling rather than conditioning forecasts on future covariates.

\subsection{Forecasting with Exogenous Variables}
Classical models incorporate external interventions \cite{box1975intervention} or regressors, such as SARIMAX and Prophet \cite{vagropoulos2016,taylor2018}. Under the historical-only paradigm (Figure~\ref{fig:exog-paradigms}(b)), CrossLinear \cite{crosslinear2025} embeds cross-correlations between target and exogenous histories, and XLinear \cite{xlinear2026} integrates past covariates via lightweight MLPs and global tokens. Bridging these setups, 2DXformer \cite{2dxformer2025} separately embeds historical measurements and timestamp-derived calendar features extending into \mbox{the forecast window}.

MQ-RNN, DeepState, and DeepAR use known future covariates for probabilistic forecasting \cite{wen2017mqrnn,rangapuram2018deepstate,salinas2020deepar}. Under full-input forecasting (Figure~\ref{fig:exog-paradigms}(d)), NBEATSx adds an exogenous branch \cite{olivares2023}; TFT, TiDE, and ExoTST employ variable selection, dense MLPs, and cross-temporal modality fusion, respectively \cite{lim2021,das2023,tayal2024exotst}. TimeXer ingests forecast-window covariates via variate tokens \cite{wang2024timexer}. DAG \cite{dag2025} models temporal correlations between past and future covariates and channel correlations with past targets, while GCGNet \cite{gcgnet2026} aligns dependency graphs between generated and observed sequences. ExoST \cite{exost2025} adapts exogenous conditioning to spatio-temporal forecasting, and Aura \cite{aura2026} integrates heterogeneous exogenous signals for aviation series.

Overall, prior work mainly develops richer fusion modules; DAG includes an ablation retaining only its target-history and future-covariate branches~\cite{dag2025}, and a concurrent submission studies how the target state modulates step-wise responses to future covariates~\cite{anonymous2026fuexomlp}. In contrast, FERN separates historical scale alignment from trainable trajectory encoding, and we examine when trajectory encoding adds value across tasks, models, and horizons.

\section{Method}

\begin{figure*}[!t]
    \centering
    \includegraphics[width=\linewidth]{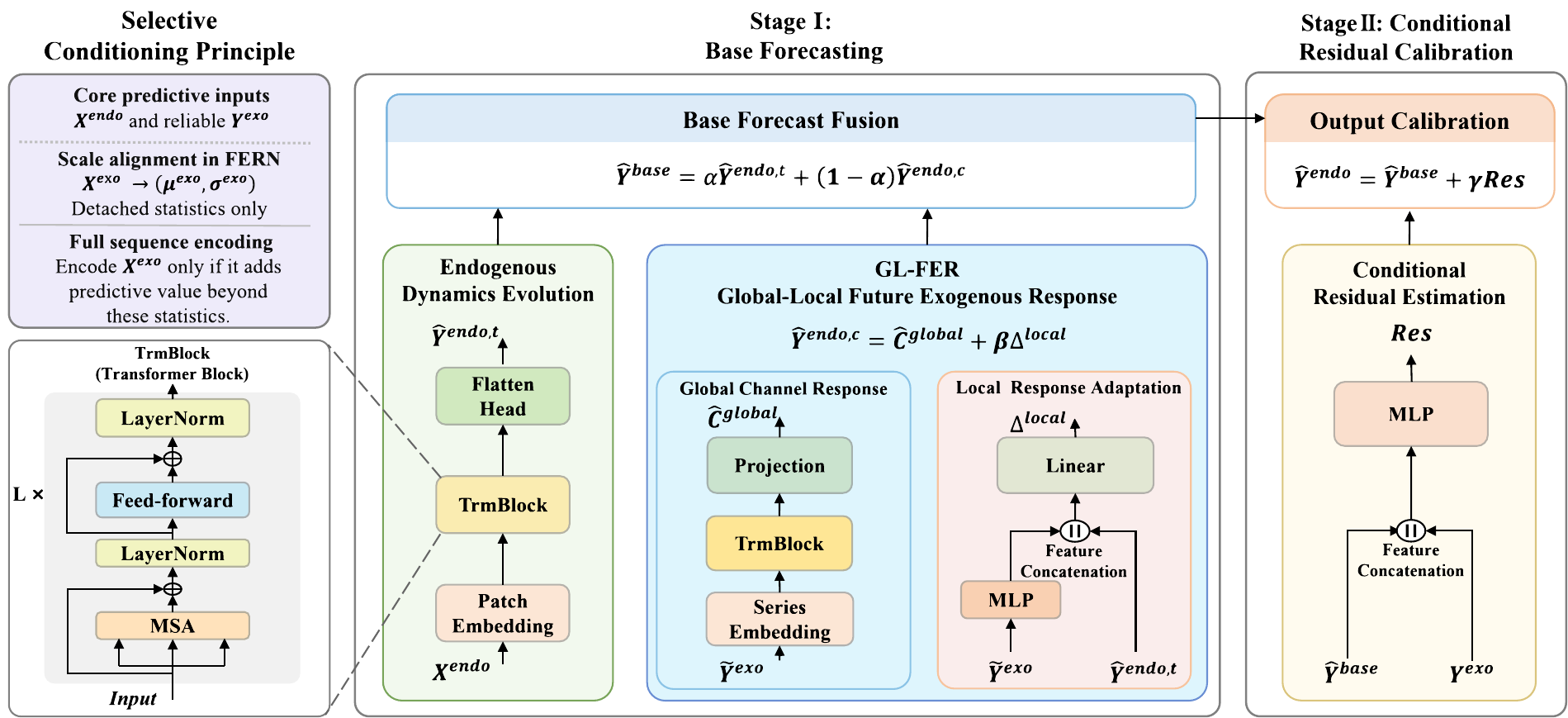}
    \caption{Overall architecture of FERN under Selective Conditioning. The trainable path uses historical endogenous dynamics and forecast-window exogenous conditions without encoding full historical exogenous sequences. Stage~I combines endogenous dynamics and the global-local future exogenous response module (GL-FER) into a base forecast, and Stage~II calibrates it with a conditional residual. GL-FER uses target-aligned future covariates, whereas Stage~II uses the training-set-standardized values.}
    \label{fig:fern-arch}
\end{figure*}

FERN implements the Selective Conditioning Principle in two stages (Figure~\ref{fig:fern-arch}). Stage~I combines a target-history forecast with GL-FER's response to future covariates, and Stage~II applies a step-wise residual calibration \mbox{in output space}.

\subsection{Problem Definition and Selective Conditioning}
TSF-X predicts future endogenous variables $Y^{endo}\in\mathbb{R}^{N\times F}$ given historical endogenous variables $X^{endo}\in\mathbb{R}^{N\times T}$, historical exogenous variables $X^{exo}\in\mathbb{R}^{D\times T}$, and forecast-window exogenous variables $Y^{exo}\in\mathbb{R}^{D\times F}$, where $N$, $D$, $T$, and $F$ denote the numbers of endogenous and exogenous variables, lookback length, and forecast horizon, respectively. Full-input models use all three sequences:
\begin{equation}
\label{eq:full-input-tsfx}
\hat{Y}^{endo}=\mathcal{F}_{\theta}(X^{endo}, X^{exo}, Y^{exo}).
\end{equation}
Because past exogenous effects may already be partly reflected in the target history, FERN excludes full $X^{exo}$ sequences from trainable feature extraction and retains only their detached sample statistics. After standardizing each channel with training-set statistics, FERN computes sample means and standard deviations $(\mu_j^{exo},\sigma_j^{exo})$ from $X_{j,1:T}^{exo}$ and $(\mu_i^{endo},\sigma_i^{endo})$ from $X_{i,1:T}^{endo}$. To express future deviations from recent conditions on the scale of target $i$, it forms $\tilde{Y}^{exo}=\{\tilde{Y}_i^{exo}\}_{i=1}^{N}$ via
\begin{equation}
\label{eq:selective-conditioning}
\begin{gathered}
\tilde{Y}_{i,j,t}^{exo}
=\frac{Y_{j,t}^{exo}-\mu_j^{exo}}{\sigma_j^{exo}}\sigma_i^{endo}+\mu_i^{endo},\\
\hat{Y}^{endo}=\mathcal{F}_{\theta}(X^{endo},\tilde{Y}^{exo},Y^{exo}).
\end{gathered}
\end{equation}
GL-FER takes $\tilde{Y}^{exo}_i\in\mathbb{R}^{D\times F}$, whereas Stage~II takes the training-set-standardized $Y^{exo}$ directly. The sample standard deviations include $\epsilon=10^{-5}$ inside the \mbox{square root}~(\mbox{Appendix}~\ref{app:normalization-scale-alignment}).

\subsection{Stage I: Base Forecasting}
Stage~I produces a base forecast $\hat{Y}^{base}$ by combining target-side endogenous dynamics with target-conditioned future exogenous responses over the horizon.

\subsubsection{Endogenous Dynamics Evolution}
The temporal branch forecasts each target from $X^{endo}$ alone. FERN normalizes each target series using its sample statistics and embeds its patches as temporal \mbox{tokens}~\mbox{\cite{nie2023}}:
\begin{equation}
\label{eq:patch-embedding}
P_i=\mathrm{PatchEmbed}(\mathrm{Patchify}(\bar{X}_i^{endo})).
\end{equation}
Here $\bar{X}_{i,t}^{endo}=(X_{i,t}^{endo}-\mu_i^{endo})/\sigma_i^{endo}$ and $P_i\in\mathbb{R}^{M\times d_t}$, where $M$ is the number of patches and $d_t$ is the token dimension. A Transformer encoder \cite{vaswani2017} models patch dependencies. For one head of width $d_{t,h}$:
\begin{equation}
\label{eq:temporal-encoder}
\begin{gathered}
Q^t=P_iW_q^t,\quad K^t=P_iW_k^t,\quad V^t=P_iW_v^t,\\
A^t=\mathrm{Softmax}\!\left(\frac{Q^t(K^t)^\top}{\sqrt{d_{t,h}}}\right),\quad S_i^t=A^tV^t.
\end{gathered}
\end{equation}
Combining all heads and layers yields $\mathrm{Enc}_t(P_i)$, which is flattened, projected, and rescaled to the target scale:
\begin{equation}
\label{eq:temporal-projection}
\hat{Y}^{endo,t}_i=\sigma_i^{endo}\mathrm{Linear}\bigl(\mathrm{Flatten}(\mathrm{Enc}_t(P_i))\bigr)+\mu_i^{endo}.
\end{equation}
This gives $\hat{Y}^{endo,t}_i\in\mathbb{R}^{F}$; stacking across all $N$ targets yields the temporal forecast $\hat{Y}^{endo,t}\in\mathbb{R}^{N\times F}$.

\subsubsection{Global-Local Future~Exogenous~Response}
GL-FER combines a global channel response capturing horizon-wide interactions across exogenous variables with a local adaptation that adjusts each forecast step. For target $i$, the global component embeds each row of $\tilde{Y}_i^{exo}$ as a variable token \cite{wang2024timexer,liu2024itransformer}:
\begin{equation}
\label{eq:exog-embedding}
U_i=\mathrm{SeriesEmbedding}(\tilde{Y}_i^{exo}),
\end{equation}
where $U_i\in\mathbb{R}^{D\times d_c}$ and $d_c$ is the token dimension. A Transformer encoder models cross-covariate interactions; for one head of width $d_{c,h}$:
\begin{equation}
\label{eq:channel-encoder}
\begin{gathered}
Q^c=U_iW_q^c,\quad K^c=U_iW_k^c,\quad V^c=U_iW_v^c,\\
A^c=\mathrm{Softmax}\!\left(\frac{Q^c(K^c)^\top}{\sqrt{d_{c,h}}}\right),\quad O_i^c=A^cV^c.
\end{gathered}
\end{equation}
The full channel encoder $\mathrm{Enc}_c(U_i)$ outputs $D$ tokens of width $d_c$, which a lightweight projection maps to \mbox{the global response}:
\begin{equation}
\label{eq:global-response}
\hat{C}_i^{global}=\mathrm{Projection}_{c}(\mathrm{Enc}_c(U_i)).
\end{equation}
Specifically, a shared affine map collapses the $D$ channels into a latent vector $z_i^c\in\mathbb{R}^{d_c}$, which a second affine map projects to $\hat{C}_i^{global}\in\mathbb{R}^{F}$.

Because the global response summarizes the full horizon, it may miss step-specific deviations. To refine each step conditioned on the target forecast, FERN views $(\tilde{Y}_i^{exo})^\top\in\mathbb{R}^{F\times D}$ as a step-wise sequence, extracts local covariate features via a point-wise MLP, and combines them~with~$\hat{Y}^{endo,t}_i$:
\begin{equation}
\label{eq:local-response}
\begin{gathered}
H_i^{exo}=\mathrm{MLP}_{w}((\tilde{Y}_i^{exo})^\top),\\
\Delta_i^{local}=\mathrm{Linear}\bigl(\mathrm{Concat}(H_i^{exo},\hat{Y}^{endo,t}_i)\bigr),
\end{gathered}
\end{equation}
where $H_i^{exo}\in\mathbb{R}^{F\times d_w}$, $\hat{Y}^{endo,t}_i$ is reshaped to $F\times 1$ before concatenation along the feature dimension, and $\Delta_i^{local}\in\mathbb{R}^{F}$. The future exogenous response for target $i$ is
\begin{equation}
\label{eq:future-exog-response}
\hat{Y}^{endo,c}_i=\hat{C}_i^{global}+\beta \Delta_i^{local},
\end{equation}
where $\beta\ge 0$ controls local adaptation and is fixed per task. Stacking $\hat{Y}^{endo,c}_i$ over all targets gives $\hat{Y}^{endo,c}\in\mathbb{R}^{N\times F}$, which FERN fuses with $\hat{Y}^{endo,t}$ to form the \mbox{Stage-I base forecast}:
\begin{equation}
\label{eq:base-forecast}
\hat{Y}^{base}=\alpha \hat{Y}^{endo,t}+(1-\alpha)\hat{Y}^{endo,c},
\end{equation}
where $\hat{Y}^{base}\in\mathbb{R}^{N\times F}$ and the fusion weight $\alpha\in[0,1]$ is fixed for each task.

\subsection{Stage II: Conditional Residual Calibration}
Stage~II jointly calibrates the Stage-I base forecasts across all $N$ targets using the training-set-standardized future covariates $Y^{exo}$. At each forecast step, it concatenates the target forecasts and exogenous channels:
\begin{equation}
\label{eq:residual-estimator}
\begin{gathered}
Z=\mathrm{Concat}\bigl((\hat{Y}^{base})^\top,(Y^{exo})^\top\bigr),\\
\mathrm{Res}=\mathrm{MLP}(Z)^\top.
\end{gathered}
\end{equation}
Here $Z\in\mathbb{R}^{F\times(N+D)}$, the shared MLP maps $N+D$ features to $N$ residuals per step, and $\mathrm{Res}\in\mathbb{R}^{N\times F}$. \mbox{The final forecast is}
\begin{equation}
\label{eq:final-prediction}
\hat{Y}^{endo}=\hat{Y}^{base}+\gamma\mathrm{Res},
\end{equation}
where $\gamma\geq0$ controls calibration strength and is fixed per dataset--horizon task. Setting $\gamma=0$ disables calibration; zero-initializing the MLP output projection ensures $\mathrm{Res}=0$ initially, so training starts from the Stage-I base forecast.

\begin{table*}[!t]
\caption{Main results averaged over the two forecast horizons on
    the 12 TSF-X datasets. Best results are bolded and second-best
    results are underlined. Wins counts first places; ties at zero are not underlined.}
    \label{tab:main-results}
    \centering
    \fontsize{8.5}{10}\selectfont
    \setlength{\tabcolsep}{0pt}
    \renewcommand{\arraystretch}{1.12}
    \def\tblsep{\hspace{0.9pt}\rule[-0.55ex]{0.35pt}{2.0ex}\hspace{0.9pt}}
    \def\tblstrut{\rule[-0.55ex]{0pt}{2.0ex}}
    \def\tblcell#1{\raisebox{-0.18ex}[0pt][0pt]{#1}}
    \def\tblrow#1{\tblstrut\tblcell{#1}}
    \def\tblpair#1#2{\tblcell{\makebox[0.5\linewidth][c]{#1}\makebox[0.5\linewidth][c]{#2}}}
    \def\tbltoprule{\noalign{\hrule height 0.60pt}}
    \def\tblmidrule{\noalign{\hrule height 0.35pt}}
    \def\tblbottomrule{\noalign{\hrule height 0.60pt}}
    \begin{tabularx}{\textwidth}{@{}C{0.075\textwidth}@{\tblsep}*{9}{>{\centering\arraybackslash}X@{\tblsep}}>{\centering\arraybackslash}X@{}}
    \tbltoprule
    \tblrow{Models} & \tblcell{FERN} & \tblcell{DAG} & \tblcell{TimeXer} & \tblcell{TFT} & \tblcell{TiDE} & \tblcell{CrossLinear} & \tblcell{Amplifier} & \tblcell{xPatch} & \tblcell{PatchTST} & \tblcell{DLinear} \\
    \tblmidrule
    \tblrow{Metrics}
    & \tblpair{MSE}{MAE}
    & \tblpair{MSE}{MAE}
    & \tblpair{MSE}{MAE}
    & \tblpair{MSE}{MAE}
    & \tblpair{MSE}{MAE}
    & \tblpair{MSE}{MAE}
    & \tblpair{MSE}{MAE}
    & \tblpair{MSE}{MAE}
    & \tblpair{MSE}{MAE}
    & \tblpair{MSE}{MAE} \\
    \tblmidrule

    \tblrow{NP}
    & \tblpair{\textbf{0.329}}{\textbf{0.327}}
    & \tblpair{\underline{0.362}}{\underline{0.344}}
    & \tblpair{0.418}{0.371}
    & \tblpair{0.379}{0.375}
    & \tblpair{0.443}{0.400}
    & \tblpair{0.371}{0.387}
    & \tblpair{0.420}{0.419}
    & \tblpair{0.379}{0.370}
    & \tblpair{0.390}{0.396}
    & \tblpair{0.442}{0.445} \\
    \tblmidrule

    \tblrow{PJM}
    & \tblpair{\underline{0.096}}{\textbf{0.180}}
    & \tblpair{\textbf{0.094}}{\underline{0.181}}
    & \tblpair{0.108}{0.199}
    & \tblpair{0.114}{0.207}
    & \tblpair{0.142}{0.247}
    & \tblpair{0.112}{0.223}
    & \tblpair{0.137}{0.247}
    & \tblpair{0.104}{0.194}
    & \tblpair{0.133}{0.259}
    & \tblpair{0.130}{0.243} \\
    \tblmidrule

    \tblrow{BE}
    & \tblpair{\textbf{0.421}}{\textbf{0.273}}
    & \tblpair{\underline{0.423}}{\underline{0.280}}
    & \tblpair{0.452}{0.290}
    & \tblpair{0.454}{0.291}
    & \tblpair{0.499}{0.325}
    & \tblpair{0.480}{0.338}
    & \tblpair{0.559}{0.413}
    & \tblpair{0.495}{0.333}
    & \tblpair{0.577}{0.432}
    & \tblpair{0.526}{0.376} \\
    \tblmidrule

    \tblrow{FR}
    & \tblpair{\textbf{0.394}}{\textbf{0.218}}
    & \tblpair{\underline{0.414}}{\underline{0.220}}
    & \tblpair{0.428}{0.241}
    & \tblpair{0.504}{0.257}
    & \tblpair{0.485}{0.282}
    & \tblpair{0.483}{0.298}
    & \tblpair{0.554}{0.408}
    & \tblpair{0.490}{0.293}
    & \tblpair{0.588}{0.410}
    & \tblpair{0.497}{0.314} \\
    \tblmidrule

    \tblrow{DE}
    & \tblpair{\textbf{0.349}}{\textbf{0.362}}
    & \tblpair{\underline{0.370}}{\underline{0.370}}
    & \tblpair{0.475}{0.418}
    & \tblpair{0.489}{0.446}
    & \tblpair{0.499}{0.447}
    & \tblpair{0.485}{0.452}
    & \tblpair{0.473}{0.441}
    & \tblpair{0.475}{0.433}
    & \tblpair{0.501}{0.455}
    & \tblpair{0.498}{0.457} \\
    \tblmidrule

    \tblrow{Energy}
    & \tblpair{\textbf{0.113}}{\textbf{0.254}}
    & \tblpair{\underline{0.124}}{\underline{0.268}}
    & \tblpair{0.163}{0.315}
    & \tblpair{0.130}{0.283}
    & \tblpair{0.153}{0.302}
    & \tblpair{0.239}{0.402}
    & \tblpair{0.233}{0.389}
    & \tblpair{0.148}{0.304}
    & \tblpair{0.227}{0.377}
    & \tblpair{0.174}{0.323} \\
    \tblmidrule

    \tblrow{Sdwpfm1}
    & \tblpair{\textbf{0.339}}{\textbf{0.387}}
    & \tblpair{\underline{0.423}}{\underline{0.461}}
    & \tblpair{0.702}{0.609}
    & \tblpair{0.482}{0.474}
    & \tblpair{0.483}{0.507}
    & \tblpair{0.426}{0.503}
    & \tblpair{0.437}{0.490}
    & \tblpair{0.631}{0.568}
    & \tblpair{0.436}{0.502}
    & \tblpair{0.449}{0.532} \\
    \tblmidrule

    \tblrow{Sdwpfm2}
    & \tblpair{\textbf{0.368}}{\textbf{0.430}}
    & \tblpair{0.478}{\underline{0.485}}
    & \tblpair{0.803}{0.653}
    & \tblpair{\underline{0.476}}{0.488}
    & \tblpair{0.486}{0.516}
    & \tblpair{0.533}{0.574}
    & \tblpair{0.491}{0.513}
    & \tblpair{0.516}{0.496}
    & \tblpair{0.510}{0.548}
    & \tblpair{0.524}{0.580} \\
    \tblmidrule

    \tblrow{Sdwpfh1}
    & \tblpair{\textbf{0.346}}{\textbf{0.407}}
    & \tblpair{\underline{0.449}}{\underline{0.486}}
    & \tblpair{0.746}{0.644}
    & \tblpair{0.479}{0.491}
    & \tblpair{0.453}{0.508}
    & \tblpair{0.557}{0.593}
    & \tblpair{0.537}{0.598}
    & \tblpair{0.498}{0.505}
    & \tblpair{0.468}{0.527}
    & \tblpair{0.579}{0.624} \\
    \tblmidrule

    \tblrow{Sdwpfh2}
    & \tblpair{\textbf{0.393}}{\textbf{0.449}}
    & \tblpair{0.523}{0.530}
    & \tblpair{0.891}{0.719}
    & \tblpair{0.566}{\underline{0.521}}
    & \tblpair{0.599}{0.584}
    & \tblpair{0.538}{0.575}
    & \tblpair{\underline{0.521}}{0.581}
    & \tblpair{0.610}{0.551}
    & \tblpair{0.549}{0.580}
    & \tblpair{0.669}{0.664} \\
    \tblmidrule

    \tblrow{Colbun}
    & \tblpair{\textbf{0.077}}{\textbf{0.128}}
    & \tblpair{\underline{0.098}}{\underline{0.155}}
    & \tblpair{0.145}{0.236}
    & \tblpair{0.238}{0.297}
    & \tblpair{0.165}{0.227}
    & \tblpair{0.127}{0.195}
    & \tblpair{0.173}{0.246}
    & \tblpair{0.154}{0.210}
    & \tblpair{0.240}{0.309}
    & \tblpair{0.157}{0.218} \\
    \tblmidrule

    \tblrow{Rapel}
    & \tblpair{\textbf{0.202}}{\textbf{0.276}}
    & \tblpair{\underline{0.230}}{\underline{0.306}}
    & \tblpair{0.344}{0.362}
    & \tblpair{0.305}{0.333}
    & \tblpair{0.320}{0.352}
    & \tblpair{0.252}{0.313}
    & \tblpair{0.257}{0.322}
    & \tblpair{0.333}{0.381}
    & \tblpair{0.269}{0.332}
    & \tblpair{0.250}{0.325} \\
    \tblmidrule

    \tblrow{Wins}
    & \tblpair{\textbf{11}}{\textbf{12}}
    & \tblpair{\underline{1}}{0}
    & \tblpair{0}{0}
    & \tblpair{0}{0}
    & \tblpair{0}{0}
    & \tblpair{0}{0}
    & \tblpair{0}{0}
    & \tblpair{0}{0}
    & \tblpair{0}{0}
    & \tblpair{0}{0} \\
    \tblbottomrule
    \end{tabularx}

\end{table*}

\subsection{Loss Function}
FERN is trained end-to-end by minimizing the $\ell_1$ loss between the final prediction and the ground truth:
\begin{equation}
\label{eq:training-loss}
L_f=\left\|Y^{endo}-\hat{Y}^{endo}\right\|_1.
\end{equation}
Appendices~\ref{app:normalization-scale-alignment}--\ref{app:fern-forward-procedure} provide full normalization, scale-alignment, and forward-pass details.

\section{Experiments}
\subsection{Experimental Setup}
\noindent\textbf{Datasets.} We evaluate FERN on 12 public TSF-X benchmarks covering electricity prices, hydropower water levels, thermal power generation, and wind power. Future covariates follow the supplied benchmark protocol, including forecast channels and future-condition proxies (Appendix~\ref{app:dataset-details}). A separate province-level load task uses operational weather forecasts available at prediction time.

\noindent\textbf{Baselines.} We compare FERN with nine baselines. DAG \cite{dag2025}, TimeXer \cite{wang2024timexer}, TFT \cite{lim2021}, and TiDE \cite{das2023} support future exogenous inputs natively or by direct configuration. For CrossLinear \cite{crosslinear2025}, Amplifier \cite{fei2025amplifier}, xPatch \cite{stitsyuk2025xpatch}, PatchTST \cite{nie2023}, and DLinear \cite{zeng2023}, which do not directly accept future covariates, we adopt the same lightweight MLP fusion module as in the TSF-X benchmark protocol \cite{dag2025}. The protocol supplies all nine baselines with target histories, past covariates, and future covariates. For these five models, the fusion MLP uses only the backbone's target forecasts and future covariates, so past covariates affect predictions only through the backbone (Appendix~\ref{app:mlp-fusion}). FERN retains $X^{exo}$ solely as \mbox{detached scale statistics}.

\noindent\textbf{Implementation details.} We report mean squared error (MSE) and mean absolute error (MAE). Lookback/horizon pairs are 60/10 and 180/30 for Colbun and Rapel, and 168/24 and 720/360 for the remaining datasets. All methods are evaluated under the unified TFB protocol \cite{qiu2024tfb}, retaining the final incomplete batch during evaluation as in TFB and TSFM-Bench \cite{tsfmbench2025}. Further implementation and reproducibility details appear in \mbox{Appendices}~\ref{app:implementation-details}~and~\ref{app:code-package}.

\subsection{Main Results}

Table~\ref{tab:main-results} compares FERN with nine baselines across 12 datasets. FERN ranks first on 11 datasets in MSE and on all 12 in MAE. On PJM, both FERN and DAG achieve an MSE of 0.057 at 24 steps, whereas DAG obtains a lower MSE at 360 steps (0.130 vs.\ 0.135); in Table~\ref{tab:main-results}, mean MAE on PJM is 0.180 for FERN vs.\ 0.181 for DAG (Appendix~\ref{app:full-results}).

Across all 24 dataset--horizon pairs, FERN attains the best average rank on both metrics: 1.29 in MSE and 1.10 in MAE (Appendix~\ref{app:rank-significance}). In three-seed runs on five representative tasks, FERN achieves lower mean MSE and MAE than DAG on every task (Appendix~\ref{app:multi-seed-stability}). In an additional comparison, FERN outperforms GCGNet in mean MSE on every dataset except PJM and in mean MAE on every dataset except Rapel (Appendix~\ref{app:gcgnet}). Appendix~\ref{app:additional-results} provides the complete results~and~analyses.

\begin{table*}[!t]
\caption{Ablation results and additional historical-exogenous
    injection variants, averaged over the two horizons. Best and
    tied-best rounded values are bolded.}
    \label{tab:ablation}
    \centering
    \fontsize{8.5}{10}\selectfont
    \setlength{\tabcolsep}{0pt}
    \renewcommand{\arraystretch}{1.12}

    \def\tblsepdata{\hspace{0.8pt}\rule[-0.55ex]{0.35pt}{2.0ex}\hspace{0.8pt}}
    \def\tblsephead{\hspace{0.8pt}\rule[-0.95ex]{0.35pt}{3.35ex}\hspace{0.8pt}}
    \let\tblsep\tblsephead
    \def\tblstrut{\rule[-0.55ex]{0pt}{2.0ex}}
    \def\tblcell#1{\raisebox{-0.15ex}[0pt][0pt]{#1}}
    \def\tblrow#1{\tblstrut\tblcell{#1}}
    \def\tblhead#1{\begin{tabular}[c]{@{}c@{}}#1\end{tabular}}
    \def\tblpair#1#2{\tblcell{\makebox[0.5\linewidth][c]{#1}\makebox[0.5\linewidth][c]{#2}}}
    \def\tbltoprule{\noalign{\hrule height 0.60pt}}
    \def\tblmidrule{\noalign{\hrule height 0.35pt}}
    \def\tblbottomrule{\noalign{\hrule height 0.60pt}}

    \begin{tabularx}{\textwidth}{@{}C{0.075\textwidth}@{\tblsep}*{9}{>{\centering\arraybackslash}X@{\tblsep}}>{\centering\arraybackslash}X@{}}
    \tbltoprule

    \tblhead{Models}
    & \tblhead{w/o\\Future}
    & \tblhead{w/o\\Endo}
    & \tblhead{w/o\\Stage II}
    & \tblhead{w/o\\GL-FER}
    & \tblhead{w/o\\Local}
    & \tblhead{w/o\\C-Global}
    & \tblhead{FERN+Hist\\Exog}
    & \tblhead{FERN+Hist\\Exog-CA}
    & \tblhead{FERN+Hist\\Exog-Gate}
    & \tblhead{FERN} \\
    \noalign{\global\let\tblsep\tblsepdata}
    \tblmidrule

    \tblrow{Metrics}
    & \tblpair{MSE}{MAE}
    & \tblpair{MSE}{MAE}
    & \tblpair{MSE}{MAE}
    & \tblpair{MSE}{MAE}
    & \tblpair{MSE}{MAE}
    & \tblpair{MSE}{MAE}
    & \tblpair{MSE}{MAE}
    & \tblpair{MSE}{MAE}
    & \tblpair{MSE}{MAE}
    & \tblpair{MSE}{MAE} \\
    \tblmidrule

    \tblrow{Sdwpfh2}
    & \tblpair{0.977}{0.711}
    & \tblpair{0.402}{0.451}
    & \tblpair{0.474}{0.505}
    & \tblpair{0.407}{0.451}
    & \tblpair{0.398}{0.453}
    & \tblpair{0.407}{\textbf{0.444}}
    & \tblpair{0.408}{0.460}
    & \tblpair{0.446}{0.489}
    & \tblpair{0.435}{0.476}
    & \tblpair{\textbf{0.393}}{0.449} \\
    \tblmidrule

    \tblrow{Sdwpfm1}
    & \tblpair{0.701}{0.607}
    & \tblpair{0.404}{0.425}
    & \tblpair{0.446}{0.463}
    & \tblpair{0.396}{0.415}
    & \tblpair{0.339}{\textbf{0.387}}
    & \tblpair{0.391}{0.410}
    & \tblpair{\textbf{0.337}}{0.389}
    & \tblpair{0.400}{0.428}
    & \tblpair{0.411}{0.431}
    & \tblpair{0.339}{\textbf{0.387}} \\
    \tblmidrule

    \tblrow{Colbun}
    & \tblpair{0.125}{0.167}
    & \tblpair{0.816}{0.650}
    & \tblpair{0.094}{0.137}
    & \tblpair{0.097}{0.148}
    & \tblpair{0.081}{0.136}
    & \tblpair{0.113}{0.148}
    & \tblpair{0.094}{0.158}
    & \tblpair{0.111}{0.176}
    & \tblpair{0.105}{0.172}
    & \tblpair{\textbf{0.077}}{\textbf{0.128}} \\
    \tblmidrule

    \tblrow{Rapel}
    & \tblpair{0.271}{0.287}
    & \tblpair{0.647}{0.544}
    & \tblpair{0.209}{0.284}
    & \tblpair{0.289}{0.298}
    & \tblpair{0.246}{0.298}
    & \tblpair{0.278}{0.302}
    & \tblpair{0.293}{0.310}
    & \tblpair{0.269}{0.314}
    & \tblpair{0.271}{0.335}
    & \tblpair{\textbf{0.202}}{\textbf{0.276}} \\
    \tblmidrule

    \tblrow{DE}
    & \tblpair{0.684}{0.512}
    & \tblpair{0.425}{0.412}
    & \tblpair{\textbf{0.349}}{\textbf{0.362}}
    & \tblpair{0.682}{0.511}
    & \tblpair{0.384}{0.383}
    & \tblpair{0.383}{0.388}
    & \tblpair{0.369}{0.373}
    & \tblpair{0.381}{0.384}
    & \tblpair{0.361}{0.369}
    & \tblpair{\textbf{0.349}}{\textbf{0.362}} \\
    \tblmidrule

    \tblrow{Average}
    & \tblpair{0.552}{0.457}
    & \tblpair{0.539}{0.496}
    & \tblpair{0.314}{0.350}
    & \tblpair{0.374}{0.365}
    & \tblpair{0.290}{0.332}
    & \tblpair{0.314}{0.338}
    & \tblpair{0.300}{0.338}
    & \tblpair{0.321}{0.358}
    & \tblpair{0.317}{0.357}
    & \tblpair{\textbf{0.272}}{\textbf{0.320}} \\
    \tblbottomrule
    \end{tabularx}

\end{table*}

\subsection{Model Analysis}
Let $S(X^{exo})=\{\mu^{exo},\sigma^{exo}\}$ denote the detached scale statistics retained by FERN. We hypothesize that once $X^{endo}$, $Y^{exo}$, and $S(X^{exo})$ are given, the full $X^{exo}$ sequence provides little additional information about $Y^{endo}$, which we express as
\begin{equation}
\label{eq:conditional-redundancy-hypothesis}
I(Y^{endo};X^{exo}\mid X^{endo},Y^{exo},S(X^{exo}))\approx 0.
\end{equation}
When the conditional mutual information in Eq.~\eqref{eq:conditional-redundancy-hypothesis} is exactly zero, full and selective inputs attain the same Bayes risk under separable MSE or MAE (Theorem~1, Appendix~\ref{app:theoretical-justification}). Under squared loss, the Bayes-risk increase from omitting the full sequence equals the expected squared distance between the full-input and selective-input conditional means (Proposition~2, Appendix~\ref{app:theoretical-justification}). Reliable future covariates alone do not imply conditional redundancy. In practice, our ablations measure how encoding past covariates affects forecast error in fitted models.

\subsubsection{Ablation Study}
We evaluate two groups of variants. The first removes key FERN components: \emph{w/o Future Exog}, \emph{w/o Endo Dynamics}, \emph{w/o Stage II}, \emph{w/o GL-FER}, \emph{w/o Local}, and \emph{w/o C-Global}, where \emph{w/o C-Global} applies the local response with unit weight (Appendix~\ref{app:fern-forward-procedure}). The second keeps the non-trainable normalization, scale-alignment pipeline, and shared FERN configuration fixed, while reintroducing full $X^{exo}$ sequences into the deep path via a CrossLinear-style correlation embedding (\mbox{FERN+HistExog}, using a temporal convolution before patch embedding), channel-wise cross-attention, or gated cross-attention.

Table~\ref{tab:ablation} reports two-horizon averages across five datasets. Removing either future covariates or endogenous dynamics raises both errors, confirming their complementary roles, and removing GL-FER or either of its subcomponents likewise degrades average accuracy. Stage~II lowers mean MSE from 0.314 to 0.272 and mean MAE from 0.350 to 0.320; across individual horizons, it reduces both errors in all seven settings with $\gamma>0$, while leaving the three $\gamma=0$ settings (DE at 24 and 360 steps, Rapel at 30 steps) unchanged.

With scale alignment fixed, all three full-history encoders increase mean MSE and MAE across the ten settings (though \mbox{FERN+HistExog} slightly lowers MSE on Sdwpfm1); \mbox{FERN+HistExog} is closest to FERN (0.300/0.338 vs.\ 0.272/0.320) and is analyzed at different horizons in~\mbox{Section}~\ref{sec:history-gain}.

\noindent\textbf{Retained scale statistics.} Across five datasets and two horizons each, removing GL-FER's scale alignment increases mean MSE/MAE by 11.3\%/9.9\%, and replacing sample-level with global covariate statistics increases them by 18.7\%/12.8\% (Appendix~\ref{app:glfer-retained-stats-alignment}). On all three datasets shared with Table~\ref{tab:ablation} (Sdwpfh2, Colbun, and Rapel), FERN achieves lower mean MSE and MAE than the global-statistics variant and all three full-history variants.

\subsubsection{Future Exogenous Utility}
We examine how the residual weight $\gamma$ and the timing of future covariates affect accuracy. For the first experiment, we train a separate model for each $\gamma$. For the second, we keep the trained model fixed and shift the covariate \mbox{window at inference}.

\begin{figure}[!t]
    \centering
    \includegraphics[width=\linewidth]{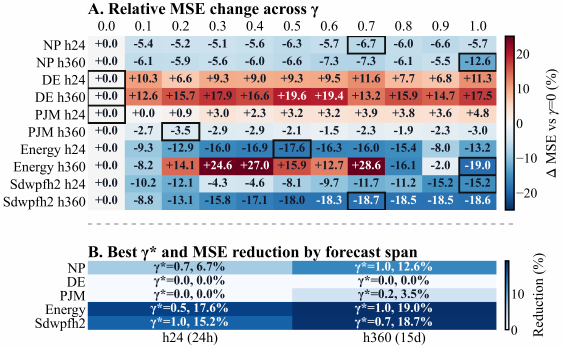}
    \caption{Residual calibration strength analysis. Panel A shows relative MSE change versus $\gamma=0$ for independently trained models (blue: reduction; red: increase). Panel B reports the optimal $\gamma^*$ and its percentage MSE reduction relative to $\gamma=0$.}
    \label{fig:gamma-analysis}
\end{figure}

\noindent\textbf{(a) Residual calibration strength.} In Figure~\ref{fig:gamma-analysis}, the lowest MSE occurs at a positive $\gamma$ in seven of the ten sweeps, whereas both horizons on DE favor $\gamma=0$. On Energy at 360 steps, $\gamma=0.7$ raises MSE by $28.6\%$ relative to $\gamma=0$, while $\gamma=1.0$ lowers it by $19.0\%$. The main experiments use fixed task configurations rather than these sweep~optima~(Appendix~\ref{app:implementation-details}).

\begin{figure}[!t]
    \centering
    \includegraphics[width=\linewidth]{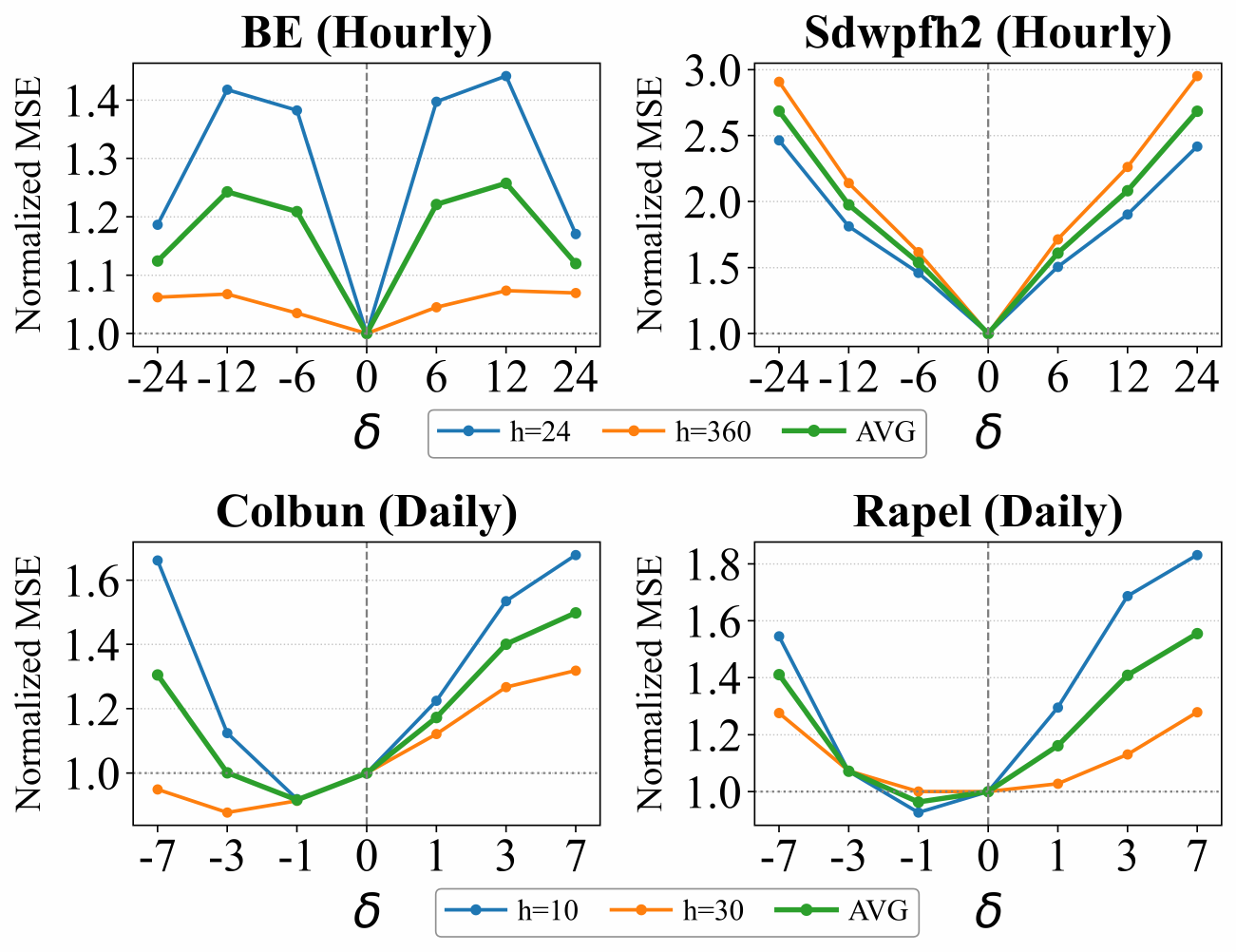}
    \caption{Temporal alignment analysis. The x-axis shifts $Y^{exo}$ by $\delta$, and the y-axis reports normalized MSE relative to $\delta=0$; panels are BE, Sdwpfh2, Colbun, and Rapel from top left to bottom right, with curves for two horizons and their average.}
    \label{fig:alignment-test}
\end{figure}

\noindent\textbf{(b) Temporal alignment.} Keeping $X^{endo}$ unchanged, we shift $Y^{exo}$ at test time by $\delta\in\{-24,-12,-6,0,6,12,24\}$ for hourly BE and Sdwpfh2 and $\delta\in\{-7,-3,-1,0,1,3,7\}$ for daily \mbox{Colbun} and Rapel. Figure~\ref{fig:alignment-test} plots $\mathrm{NormMSE}(\delta)=\mathrm{MSE}(\delta)/\mathrm{MSE}(0)$, where the green curve averages the two-horizon ratios at each shift. Positive shifts raise this average normalized MSE on all four datasets; on BE, it rises by $12.0\%$ at $\delta=+24$ hours vs.\ $25.7\%$ at $\delta=+12$ hours. At $\delta=-1$ day, the average normalized MSE dips slightly below $1$ on both hydropower datasets, consistent with hydrological lag.

\subsubsection{Selective Input Analysis on Existing TSF-X Models}
We extend the input analysis in Table~\ref{tab:ablation} to four baselines. Table~\ref{tab:selective-input} compares Full Input ($X^{endo},X^{exo},Y^{exo}$) and Selective Input ($X^{endo},Y^{exo}$) at two horizons per dataset. We keep model settings and raw future covariates fixed. For DAG with Selective Input, we zero past covariates before computing the sample statistics used to scale future inputs.

Selective Input lowers mean MSE and MAE for DAG and CrossLinear (which explicitly encode historical correlations) but raises both for TimeXer and TiDE (which lack detached scale alignment); FERN outperforms all four selective-input baselines on both metrics.

\begin{table}[t]
\caption{Full and selective inputs on PJM, Sdwpfm1, Sdwpfm2, and Colbun. $\Delta=(\mathrm{Selective}-\mathrm{Full})/\mathrm{Full}\times100\%$. Negative values indicate lower error. Average $\Delta$ is the mean across models.}
\label{tab:selective-input}
\centering
\small
\setlength{\tabcolsep}{1.5pt}
\renewcommand{\arraystretch}{1.08}
\begin{tabular*}{\columnwidth}{@{\extracolsep{\fill}}ccccccc@{}}
\toprule
Models & Full & Selective & $\Delta$ & Full & Selective & $\Delta$ \\
\cmidrule(lr){2-7}
Metrics & \multicolumn{3}{c}{MSE} & \multicolumn{3}{c}{MAE} \\
\cmidrule(lr){2-4}\cmidrule(lr){5-7}
DAG & 0.273 & 0.260 & -4.66\% & 0.320 & 0.313 & -2.19\% \\
CrossLinear & 0.299 & 0.294 & -1.65\% & 0.373 & 0.370 & -0.81\% \\
TimeXer & 0.439 & 0.445 & 1.29\% & 0.424 & 0.435 & 2.54\% \\
TiDE & 0.319 & 0.343 & 7.69\% & 0.374 & 0.382 & 2.15\% \\
Average & 0.333 & 0.336 & 0.67\% & 0.373 & 0.375 & 0.42\% \\
\bottomrule
\end{tabular*}

\end{table}

\subsubsection{Efficiency}
\begin{figure}[!t]
    \centering
    \includegraphics[width=\linewidth]{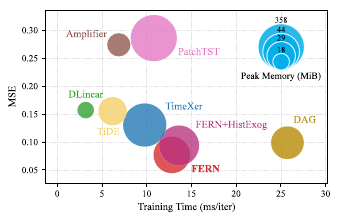}
    \caption{Efficiency on Colbun. Each point averages test MSE, training time per step, and peak memory over separate 10- and 30-step profiling runs on one RTX 4090 (batch size 64). Bubble size indicates peak memory rank.}
    \label{fig:efficiency}
\end{figure}

On Colbun (Figure~\ref{fig:efficiency}), FERN achieves the lowest test MSE and takes about half as long per training step as DAG (12.8 vs.\ 25.7~ms), with comparable peak memory (43.5 vs.\ 40.0~MiB). FERN+HistExog takes 13.6~ms per step and peaks at 43.6~MiB.

\subsubsection{Province-Level Forecasting}
\begin{figure}[!t]
    \centering
    \includegraphics[width=\linewidth]{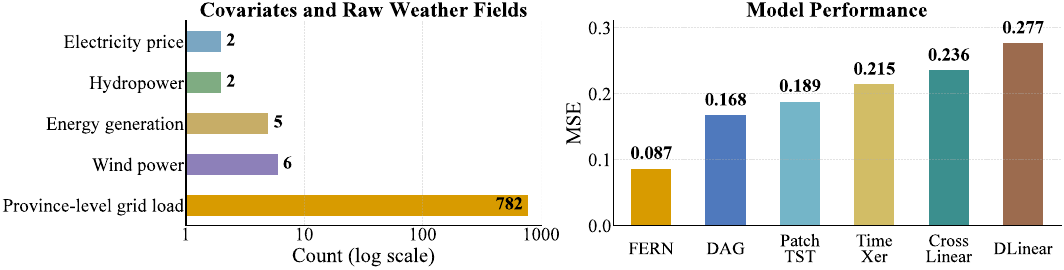}
    \caption{Day-ahead load forecasting. Left: public-benchmark covariate counts and the 782 raw provincial weather fields (aggregated into 17 model inputs). Right: provincial test MSE.}
    \label{fig:scalability}
\end{figure}

For day-ahead provincial load forecasting, we use seven days of 15-minute load history (672 steps) to predict the next day (96 steps) using the latest available GFS, ICON, and ECMWF weather forecasts at each origin. Averaging matching attributes across sources and locations reduces 782 raw fields to 17 weather channels shared by all models (Appendix~\ref{app:dataset-details}). In Figure~\ref{fig:scalability}, FERN achieves the lowest test MSE (0.087 vs.\ 0.168 for DAG).

\subsubsection{Parameter and Lookback Sensitivity}
On DE, PJM, Energy, and Sdwpfh2 (Appendix~\ref{app:parameter-sensitivity}), fusion weights $\alpha\in[0.5,0.7]$ consistently yield low MSE, whereas MSE varies little for $\beta\in[0.3,0.9]$. Preferred patch lengths and endogenous dimensions $d_t$ vary by dataset (e.g., $d_t=512$ on DE vs.\ $d_t=64$ on Energy), while exogenous dimensions $d_c\in\{64,128\}$ perform well, with DE and Energy favoring $d_c=128$.

\begin{samepage}We also compare FERN with CrossLinear, TimeXer, and PatchTST across six lookback lengths on NP, PJM, Sdwpfh1, and Sdwpfm2. FERN achieves the lowest unrounded MSE in all 24 settings, while the optimal lookback varies by task (Appendix~\ref{app:parameter-sensitivity}).\par\end{samepage}

\subsubsection{When Does Encoding Past Covariate Trajectories Help?}
\label{sec:history-gain}
\begin{figure}[!t]
    \centering
    \includegraphics[width=\linewidth]{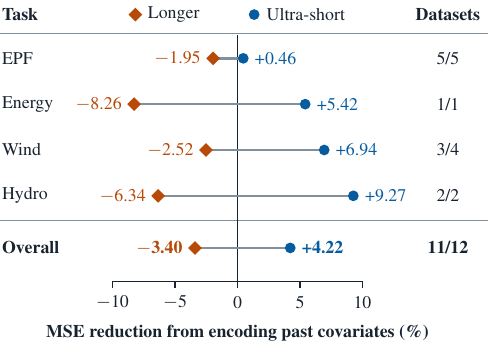}
    \caption{Mean relative MSE reduction from adding historical exogenous encoding to FERN. Ultra-short and longer horizons are $\{1,3\}$ and $\{7,10\}$ steps for hydro and $\{1,3,6\}$ and $\{12,24\}$ for other tasks. Each dataset--horizon pair has equal weight. The last column counts datasets with a higher mean gain \mbox{at ultra-short horizons}.}
    \label{fig:history-gain}
\end{figure}

We test whether encoding past covariate trajectories improves forecasts beyond their means and standard deviations. Figure~\ref{fig:history-gain} compares FERN and \mbox{FERN+HistExog} with no added noise, using fixed lookbacks of 60 steps for hydropower and 168 for the other tasks.

Encoding past trajectories lowers MSE in 26 of 34 ultra-short settings (mean reduction of $4.22\%$), whereas at the longer horizons in this sweep (7--10 steps for hydropower; 12--24 otherwise) it lowers MSE in 7 of 24 settings and raises it by $3.40\%$ on average. All four task groups follow this pattern on average, most strongly in hydropower ($+9.27\%$ to $-6.34\%$, where positive values favor history encoding).

On 11 of 12 datasets, the mean gain is higher at ultra-short horizons; the sole exception is Sdwpfm1, where past weather lowers MSE by $4.27\%$ at ultra-short horizons vs.\ $5.26\%$ at longer ones. Past covariates may capture short-lived effects useful only for the next few steps, so on new tasks we recommend evaluating a history encoder at the intended horizon. Appendix~\ref{app:horizon-boundary} examines how these gains shift under future-covariate noise.

\section{Conclusion}
Past covariates can provide a useful scale reference even when encoding their full trajectories adds little predictive value. Guided by this insight, we propose the \emph{Selective Conditioning Principle}, which prioritizes target history and known or reliably estimated future covariates. Our analysis further shows that replacing full historical exogenous trajectories with their detached means and standard deviations preserves full-input Bayes risk under separable MSE and MAE when conditional redundancy holds.

We instantiate this principle in FERN, a two-stage forecasting framework that excludes full covariate histories from trainable feature extraction and uses their sample statistics to express future deviations on each target's scale. In Stage~I, GL-FER models horizon-wide interactions among future covariates and adjusts each step conditioned on the target-history forecast before forming a base forecast. In Stage~II, a residual MLP with a zero-initialized output projection jointly calibrates all target base forecasts using the training-set-standardized future covariates.

Across 12 public TSF-X benchmarks, FERN achieves the best overall accuracy among ten methods (Table~\ref{tab:main-results}), ranking first in MSE on 11 datasets and in MAE on all 12, while also attaining the lowest test MSE on a day-ahead provincial load task and training roughly twice as fast per step as DAG on Colbun. Ablations show that removing GL-FER's scale alignment or replacing sample statistics with global ones raises mean error, whereas reintroducing any of the three full-history encoders also increases average MSE and MAE. Across the horizons tested, adding a history encoder to FERN reduces MSE more often at ultra-short horizons than at longer ones. Future work could use the forecast horizon and estimates of future-covariate uncertainty to decide when to encode past trajectories.

\section*{Acknowledgements}
This work was supported by the National Key R\&D Program of China (Grant No. 2023YFB4302500).

\section*{Impact Statement}
Accurate day-ahead load and energy forecasts can help grid operators schedule generation and allocate reserve capacity. Because FERN relies on forecast-window covariates, inaccurate or unavailable weather forecasts may cause operators to underestimate demand and schedule insufficient reserves, whereas overestimation can increase reserve costs. The province-level load data are not publicly released because of authorization, confidentiality, and \mbox{power-system security constraints}.
\bibliographystyle{icml2027}

\begingroup
\AddToHookNext{cmd/bibitem/before}{\parfillskip=0pt plus 0.36\linewidth\relax\finalhyphendemerits=2000000\relax}
\bibliography{references_preprint}
\endgroup

\clearpage
\appendix
\raggedbottom
\makeatletter
\setlength{\@fptop}{0pt}
\setlength{\@dblfptop}{0pt}
\setlength{\@fpsep}{8pt}
\setlength{\@dblfpsep}{8pt}
\makeatother
\section{Experimental Details}
\label{app:experimental-details}

\subsection{Dataset Details}
\label{app:dataset-details}
We evaluate FERN on 12 public TSF-X datasets with future exogenous variables and a separate province-level load forecasting case using operational weather forecasts. Following TFB~\cite{qiu2024tfb} and DAG~\cite{dag2025}, the public benchmarks comprise five electricity price forecasting (EPF) datasets (NP, PJM, BE, FR, and DE~\cite{lago2021epf}) and seven DAG benchmarks (Energy, Colbun, Rapel, Sdwpfh1, Sdwpfh2, Sdwpfm1, and Sdwpfm2), covering electricity prices, thermal generation, hydropower, and wind power across diverse sampling frequencies and lookback lengths. Table~\ref{tab:dataset-stats} summarizes their statistics, covariates, splits, and~$T/F$~settings.

\begin{table*}[!t]
\caption{Public benchmark statistics. \#Exo. counts forecast-window exogenous variables; $T/F$ denotes the~lookback/forecast-horizon~pair.}
\label{tab:dataset-stats}
\centering
{\small
\setlength{\tabcolsep}{1.2pt}
\renewcommand{\arraystretch}{1.00}
\begin{tabular*}{\textwidth}{@{\extracolsep{\fill}}c c c c c c c@{}}
\toprule
Dataset & \#Exo. & Target / forecast-window covariates & Freq. & Length & Split & $T/F$ \\
\midrule
NP & 2 & Nord Pool price / grid load, wind power & 1 Hour & 52,416 & 7:1:2 & 168/24; 720/360 \\
PJM & 2 & PJM price / system load, zonal load & 1 Hour & 52,416 & 7:1:2 & 168/24; 720/360 \\
BE & 2 & Belgian price / generation, system load & 1 Hour & 52,416 & 7:1:2 & 168/24; 720/360 \\
FR & 2 & French price / generation, system load & 1 Hour & 52,416 & 7:1:2 & 168/24; 720/360 \\
DE & 2 & German price / renewable generation, Amprion zonal load & 1 Hour & 52,416 & 7:1:2 & 168/24; 720/360 \\
Energy & 5 & Thermal generation / battery, geothermal, hydro, solar, wind & 1 Hour & 13,064 & 7:1:2 & 168/24; 720/360 \\
Sdwpfm1 & 6 & Active power / ERA5 reanalysis weather features & 30 Min. & 29,281 & 7:1:2 & 168/24; 720/360 \\
Sdwpfm2 & 6 & Active power / ERA5 reanalysis weather features & 30 Min. & 29,281 & 7:1:2 & 168/24; 720/360 \\
Sdwpfh1 & 6 & Active power / ERA5 reanalysis weather features & 1 Hour & 14,641 & 7:1:2 & 168/24; 720/360 \\
Sdwpfh2 & 6 & Active power / ERA5 reanalysis weather features & 1 Hour & 14,641 & 7:1:2 & 168/24; 720/360 \\
Colbun & 2 & Water level / precipitation, tributary inflow & 1 Day & 2,958 & 7:1:2 & 60/10; 180/30 \\
Rapel & 2 & Water level / precipitation, tributary inflow & 1 Day & 3,366 & 7:1:2 & 60/10; 180/30 \\
\bottomrule
\end{tabular*}
}

\end{table*}

The EPF datasets record hourly electricity prices in the Nordic, US, Belgian, French, and German markets, with load or generation forecasts as exogenous channels; we retain the benchmark-provided forecast-window values at both evaluated horizons. Energy uses Chilean thermal generation as the target and battery, geothermal, hydroelectric, solar, and wind generation as exogenous variables. Colbun and Rapel are daily hydropower datasets with precipitation and tributary inflow as covariates. Sdwpfh1, Sdwpfh2, Sdwpfm1, and Sdwpfm2 are wind-power datasets using ERA5 reanalysis features~\cite{hersbach2020era5} as idealized future-weather proxies; Energy, Colbun, and Rapel likewise use the supplied future-condition proxies under the benchmark protocol. These benchmarks measure accuracy given the supplied covariates, whose quality in practice can vary with forecast lead time.

Weather forecasts are commonly used as inputs for electricity demand forecasting~\cite{taylor2003weather,hong2016gefcom}. The province-level case uses 15-minute grid load from 1 January 2023 to 4 January 2025 (70,464 observations), with a chronological split of approximately 21:2:1 and a lookback/horizon of $672/96$. Operational forecast products from GFS~\cite{gfs2026}, ICON~\cite{icon2026}, and ECMWF IFS~\cite{ecmwf2026} cover 46 locations and 17 meteorological attributes, yielding 782 raw weather fields. For each prediction origin, we use the latest available day-ahead forecasts under an \emph{ex ante} information setting~\cite{hyndman2021fpp3} and average matching meteorological attributes across selected source--location files to obtain 17 weather channels shared by all compared models. This dataset is not publicly available because of authorization, confidentiality, and power-system security constraints.

\subsection{Implementation Details}
\label{app:implementation-details}
On the public benchmarks, MSE and MAE are computed on the target scale standardized using training-split statistics:
\begin{equation}
\label{app:eq:metrics}
\begin{gathered}
\mathrm{MSE} = \frac{1}{NF}\sum_{i=1}^{N}\sum_{t=1}^{F}\left(Y^{endo}_{i,t}-\hat{Y}^{endo}_{i,t}\right)^2, \\
\mathrm{MAE} = \frac{1}{NF}\sum_{i=1}^{N}\sum_{t=1}^{F}\left|Y^{endo}_{i,t}-\hat{Y}^{endo}_{i,t}\right|.
\end{gathered}
\end{equation}
Here $N$ and $F$ denote the number of endogenous variables and the forecast horizon, respectively; both metrics depend on the target scale~\cite{hyndman2006accuracy}. Colbun and Rapel use lookback/horizon pairs of $60/10$ and $180/30$, whereas all other public benchmarks use $168/24$ and $720/360$. We follow the TFB protocol~\cite{qiu2024tfb} without dropping the last incomplete batch, and unless stated otherwise, results use seed 2021.

FERN is implemented in Python~3.8.20 with PyTorch~2.4.1+cu121~\cite{paszke2019pytorch} and CUDA~12.1, and trained on a single NVIDIA RTX 4090 GPU using Adam~\cite{kingma2015adam} and $\ell_1$ loss. The host machine is equipped with an Intel Xeon Platinum 8462Y+ CPU, 503~GiB RAM, and Ubuntu~24.04.3 LTS. The batch size starts at 64 and is halved when needed to fit GPU memory, down to a minimum of 8.

Table~\ref{tab:hyperparams} lists the bounded candidate values for FERN hyperparameters; \texttt{type1} halves the learning rate each epoch, whereas \texttt{type3} keeps the initial rate for the first two epochs and multiplies it by $0.9$ per epoch thereafter. Protocol- and architecture-fixed settings remain unchanged. Model-specific hyperparameters, including $\gamma$, are fixed per dataset--horizon task from these candidate values and held constant across reported runs, with no per-sample or per-window adaptation. For historical-exogenous injection ablations, shared FERN settings are inherited from the corresponding full-model task configuration, and only variant-specific switches or parameters change.

\begin{table*}[!t]
\caption{Bounded candidate values for FERN hyperparameters. The Cartesian product is not exhaustively searched; configurations are fixed for each dataset and horizon.}
\label{tab:hyperparams}
\centering
{\small
\setlength{\tabcolsep}{3pt}
\renewcommand{\arraystretch}{1.12}
\begin{tabular*}{\textwidth}{@{\extracolsep{\fill}}C{3.2cm} C{4.8cm} C{6.5cm}@{}}
\toprule
Parameter & Description & Values \\
\midrule
Fusion weight $\alpha$ & Stage I fusion & $\{0,0.05,\ldots,1.00\}$ \\
Local strength $\beta$ & Local response & $\{0,0.05,\ldots,1.00\}$ \\
Residual strength $\gamma$ & Stage II calibration & $\{0,0.05,\ldots,1.00\}$ \\
Patch length & Endogenous patch length & $\{4,8,16,30,32,48,64\}$ \\
Patch stride & Endogenous patch stride & $\{4,8,16,30,32,48,64\}$ \\
$d_t$ & Endogenous-branch dimension & $\{64,128,256,512,1024,2048\}$ \\
$d_c$ & Exog.-response dimension & $\{64,128,256,512,1024,2048\}$ \\
Temporal FFN width & Endogenous-branch FFN dim. & $\{64,128,256,512,1024,2048\}$ \\
Exog. FFN width & Future-exog. FFN dim. & $\{64,128,256,512,768,1024,2048\}$ \\
Temporal heads & Endogenous-branch attention heads & $\{1,2,4,8,16\}$ \\
Exog.-response heads & Future-exog. attention heads & $\{1,2,4,8,16\}$ \\
Temporal dropout & Endogenous-branch dropout & $\{0,0.05,\ldots,0.90\}$ \\
Exog. dropout & Future-exog. dropout & $\{0,0.05,\ldots,0.90\}$ \\
Residual hidden & Residual MLP dim. & $\{64,128,256,512,1024,2048\}$ \\
Learning rate & Adam learning rate & $\{1,5\}\times\{10^{-4},10^{-3}\}$ \\
LR schedule & Learning-rate adjustment & \{type1, type3\} \\
\bottomrule
\end{tabular*}
}

\end{table*}

\subsection{Normalization and Scale Alignment}
\label{app:normalization-scale-alignment}
Instance-level normalization has been used to address distribution shift in time series forecasting~\cite{kim2022revin,fan2023dishts}. We first standardize each channel using fixed training-split statistics; all model notation uses these standardized inputs. FERN retains historical exogenous variables only as detached sample-level scale statistics for GL-FER. For each sample, the endogenous statistics are computed from the historical endogenous window:
\begin{equation}
\label{app:eq:endogenous-statistics}
\begin{gathered}
\mu_i^{endo}
=\frac{1}{T}\sum_{t=1}^{T}X_{i,t}^{endo},\\
\left(\sigma_i^{endo}\right)^2
=\frac{1}{T}\sum_{t=1}^{T}\left(X_{i,t}^{endo}-\mu_i^{endo}\right)^2+\epsilon.
\end{gathered}
\end{equation}
The exogenous statistics are computed analogously from the historical exogenous window $X_{j,1:T}^{exo}$, yielding $\mu_j^{exo}$ and $\sigma_j^{exo}$. FERN then applies
\begin{equation}
\label{app:eq:normalization}
\begin{gathered}
\bar{X}_{i,t}^{endo}
=\frac{X_{i,t}^{endo}-\mu_i^{endo}}{\sigma_i^{endo}},\\
\bar{Y}_{j,t}^{exo}
=\frac{Y_{j,t}^{exo}-\mu_j^{exo}}{\sigma_j^{exo}}.
\end{gathered}
\end{equation}
Both sample variances add $\epsilon=10^{-5}$ before taking the square root.
For each target variable $i$, the normalized future exogenous variables are aligned to the target scale for $i=1,\ldots,N$, $j=1,\ldots,D$, and $t=1,\ldots,F$:
\begin{equation}
\label{app:eq:scale-alignment}
\tilde{Y}_{i,j,t}^{exo}
=\bar{Y}_{j,t}^{exo}\sigma_i^{endo}+\mu_i^{endo}.
\end{equation}
The temporal branch operates on $\bar{X}^{endo}$ and its forecast is returned to the target scale using $\sigma_i^{endo}$ and $\mu_i^{endo}$ before branch fusion. GL-FER uses the aligned window $\tilde{Y}_{i}^{exo}\in\mathbb{R}^{D\times F}$ for target $i$, whereas Stage~II receives $Y^{exo}$ directly after training-set standardization. Historical covariates enter FERN solely through their detached means and~standard~deviations.

\subsection{FERN Forward Procedure and Module Interfaces}
\label{app:fern-forward-procedure}
Algorithm~\ref{alg:fern} summarizes the forward pass corresponding to the two-stage design in the main paper. FERN first builds a base forecast from endogenous dynamics and the future-exogenous response, and then applies a lightweight residual calibration using the forecast-window exogenous variables.

\begin{algorithm}[H]
\caption{FERN Forward Pass}
\label{alg:fern}
\renewcommand{\algorithmicrequire}{\textbf{Input:}}
\renewcommand{\algorithmicensure}{\textbf{Output:}}
\begin{algorithmic}[1]
\REQUIRE $X^{endo}$, $X^{exo}$, $Y^{exo}$
\ENSURE $\hat{Y}^{endo}$
\STATE Compute detached sample-level statistics separately for $X^{endo}$ and $X^{exo}$
\STATE Normalize $X^{endo}$ to $\bar{X}^{endo}$ and $Y^{exo}$ to $\bar{Y}^{exo}$ using sample statistics (keeping $Y^{exo}$ for Stage~II)
\STATE Align normalized future covariates to the scale of each target to obtain $\tilde{Y}^{exo}_i$
\STATE Encode target patches with $\mathrm{Enc}_t$, then project and rescale to obtain $\hat{Y}^{endo,t}$
\STATE Compute GL-FER responses target-wise:
\FOR{$i=1$ to $N$}
\STATE \quad $U_i\gets\mathrm{SeriesEmbedding}(\tilde{Y}^{exo}_i)$
\STATE \quad $\hat{C}_i^{global}\gets\mathrm{Projection}_{c}(\mathrm{Enc}_c(U_i))$
\STATE \quad $H_i^{exo}\gets\mathrm{MLP}_{w}((\tilde{Y}^{exo}_i)^\top)$
\STATE \quad $V_i\gets\mathrm{Concat}(H_i^{exo},\hat{Y}^{endo,t}_i)$
\STATE \quad $\Delta_i^{local}\gets\mathrm{Linear}(V_i)$
\STATE \quad $\hat{Y}^{endo,c}_i\gets\hat{C}_i^{global}+\beta\Delta_i^{local}$
\ENDFOR
\STATE Stack $\{\hat{Y}^{endo,c}_i\}_{i=1}^{N}$ to obtain $\hat{Y}^{endo,c}$
\STATE Compute base forecast:
\STATE \quad $\hat{Y}^{base}\gets \alpha\hat{Y}^{endo,t}+(1-\alpha)\hat{Y}^{endo,c}$
\STATE $Z\gets\mathrm{Concat}((\hat{Y}^{base})^\top,(Y^{exo})^\top)$
\STATE $\mathrm{Res}\gets\mathrm{MLP}_{N+D\to N}(Z)^\top$
\STATE Output:
\STATE \quad $\hat{Y}^{endo}\gets \hat{Y}^{base}+\gamma\mathrm{Res}$
\STATE \textbf{return} $\hat{Y}^{endo}$
\end{algorithmic}
\end{algorithm}

Table~\ref{tab:fern-interface} summarizes the tensor shapes, modules, and roles across the forward pass (with $\hat{Y}^{endo,t}_i$ reshaped to $F\times 1$ before concatenation in line~10 of Algorithm~\ref{alg:fern}). Historical exogenous variables supply only detached scale statistics, whereas the trainable paths use target history and two representations of the forecast-window covariates.

\begin{table}[!htbp]
\caption{Tensor interfaces in the FERN forward pass. The batch dimension is omitted.}
\label{tab:fern-interface}
\centering
{\footnotesize
\setlength{\tabcolsep}{2pt}
\renewcommand{\arraystretch}{1.02}
\begin{tabularx}{\linewidth}{@{}l c >{\raggedright\arraybackslash}p{2.15cm} >{\raggedright\arraybackslash}X@{}}
\toprule
Object & Shape & Module & Role \\
\midrule
$X^{endo}$ & $N\times T$ & input & endog. history \\
$X^{exo}$ & $D\times T$ & preproc. & detached stats \\
$Y^{exo}$ & $D\times F$ & preproc./Stage II & future covariates \\
$\tilde{Y}^{exo}_{i}$ & $D\times F$ & GL-FER & aligned future exog. \\
$\hat{Y}^{endo,t}$ & $N\times F$ & Endo. dynamics & temporal pred. \\
$\hat{Y}^{endo,c}$ & $N\times F$ & GL-FER & exog. response \\
$\hat{Y}^{base}$ & $N\times F$ & Stage-I fusion & base forecast \\
$Z$ & $F\times(N+D)$ & Stage II & residual input \\
$\mathrm{Res}$ & $N\times F$ & Stage II & residual correction \\
$\hat{Y}^{endo}$ & $N\times F$ & output & final pred. \\
\bottomrule
\end{tabularx}
}

\end{table}

\paragraph{Ablation variants.} In \emph{w/o Future Exog}, the temporal branch supplies the forecast and Stage~II is disabled ($\gamma=0$). \emph{w/o Endo Dynamics} keeps target-scale statistics, the global exogenous response, and Stage~II. \emph{w/o GL-FER} passes the temporal forecast directly to Stage~II, and \emph{w/o C-Global} uses the local response with unit weight ($\beta=1$). \emph{FERN+HistExog} applies a CrossLinear-style temporal convolution (kernel size 3) to normalized target and covariate histories, mixing its output with target history via a learned scalar before patching. \emph{FERN+HistExog-CA} and \emph{FERN+HistExog-Gate} instead use channel-wise cross-attention before patching with learned scalar mixing and element-wise sigmoid gating, respectively.

\subsection{MLP Fusion Module}
\label{app:mlp-fusion}
For baselines that cannot directly consume future exogenous variables, we add a lightweight MLP fusion module under the same evaluation protocol. The backbone receives both historical inputs, and this fusion wrapper retains only the target channels of its horizon forecast:
\begin{equation}
\label{app:eq:baseline-latent}
z=[\theta_{\mathrm{Model}}(X^{endo},X^{exo})]_{\mathrm{target}},
\end{equation}
where $z\in\mathbb{R}^{N\times F}$. The MLP concatenates $z$ and $Y^{exo}\in\mathbb{R}^{D\times F}$ and maps $N+D$ features to $N$ targets per step:
\begin{equation}
\label{app:eq:mlp-fusion-output}
\hat{Y}^{endo}=\theta_{\mathrm{MLP}}([z;Y^{exo}]).
\end{equation}
For DLinear, PatchTST, and xPatch, channel-independent computation makes their pre-fusion target forecasts depend only on target histories. CrossLinear can use historical covariates through its correlation embedding, as can Amplifier when its cross-channel block is enabled.

\subsection{Code and Reproducibility}
\label{app:code-package}
The public-benchmark evaluation uses the datasets and settings described in Appendix~\ref{app:dataset-details} and Appendix~\ref{app:implementation-details}. Appendix~\ref{app:fern-forward-procedure} gives the FERN forward procedure, and Appendix~\ref{app:mlp-fusion} specifies the baseline adaptation. The province-level case uses non-public load data.

\subsection{Benchmark Input Protocol}
\label{app:benchmark-overview}
Table~\ref{tab:main-input-protocol} summarizes the benchmark input protocol.

\begin{table}[H]
\caption{Benchmark input protocol. ``stats'' denotes detached sample statistics. Under MLP fusion, ``backbone'' lets cross-channel blocks use $X^{exo}$, whereas ``supplied'' passes $X^{exo}$ to a channel-independent backbone without affecting target \mbox{channels}~(\mbox{Appendix}~\ref{app:mlp-fusion}).}
\label{tab:main-input-protocol}
\centering
{\fontsize{8.5}{10}\selectfont
\setlength{\tabcolsep}{2.5pt}
\renewcommand{\arraystretch}{1.04}
\begin{tabularx}{\linewidth}{@{}>{\raggedright\arraybackslash}Xccc@{}}
\toprule
Models & $X^{endo}$ & $X^{exo}$ & $Y^{exo}$ path \\
\midrule
FERN & encoded & stats & GL-FER + Stage II \\
DAG, TimeXer, TFT, TiDE & encoded & encoded & native \\
CrossLinear, Amplifier & encoded & backbone & MLP fusion \\
xPatch, PatchTST, DLinear & encoded & supplied & MLP fusion \\
\bottomrule
\end{tabularx}
}
\end{table}

\twocolumn[
\section{Additional Results}
\label{app:additional-results}
\subsection{Full Forecasting Results}
\label{app:full-results}
Table~\ref{tab:full-results} reports both horizons for all 12 datasets. Horizon scores for the nine baselines match Table~2 of the first preprint of \citet{dag2025} (arXiv:2509.14933v1), including xPatch and DLinear. We average unrounded scores for FERN and three-decimal horizon scores for the baselines (retaining reported averages for TFT). On PJM, DAG's two MAEs (0.143 and 0.218) average to 0.1805, rounded here to 0.181 (0.180 in the original table).

\begin{minipage}{\textwidth}
\captionof{table}{Full forecasting results on the 12 TSF-X datasets. ``Avg'' denotes the average over the two forecasting horizons. Best displayed values are bolded. When the best value is unique, second-best values are underlined.}
\label{tab:full-results}
\centering
{\fontsize{8}{9.5}\selectfont
\setlength{\tabcolsep}{0pt}
\renewcommand{\arraystretch}{1.00}
\def\fullsep{\hspace{0.8pt}\rule[-0.55ex]{0.35pt}{2.0ex}\hspace{0.8pt}}
\begin{tabular*}{\textwidth}{@{\extracolsep{\fill}}C{0.034\textwidth}C{0.040\textwidth}!{\fullsep}*{9}{C{0.0435\textwidth}C{0.0435\textwidth}!{\fullsep}}C{0.0435\textwidth}C{0.0435\textwidth}@{}}
\toprule
\multicolumn{2}{c!{\fullsep}}{Models}
& \multicolumn{2}{c!{\fullsep}}{FERN}
& \multicolumn{2}{c!{\fullsep}}{DAG}
& \multicolumn{2}{c!{\fullsep}}{TimeXer}
& \multicolumn{2}{c!{\fullsep}}{TFT}
& \multicolumn{2}{c!{\fullsep}}{TiDE}
& \multicolumn{2}{c!{\fullsep}}{CrossLinear}
& \multicolumn{2}{c!{\fullsep}}{Amplifier}
& \multicolumn{2}{c!{\fullsep}}{xPatch}
& \multicolumn{2}{c!{\fullsep}}{PatchTST}
& \multicolumn{2}{c}{DLinear} \\
\midrule
\multicolumn{2}{c!{\fullsep}}{Metrics}
& MSE & MAE
& MSE & MAE
& MSE & MAE
& MSE & MAE
& MSE & MAE
& MSE & MAE
& MSE & MAE
& MSE & MAE
& MSE & MAE
& MSE & MAE \\
\midrule
\multirow{3}{*}{\datasetrotlabel{NP}} & 24 & \textbf{0.191} & \textbf{0.231} & \underline{0.202} & \underline{0.237} & 0.236 & 0.266 & 0.219 & 0.249 & 0.284 & 0.301 & 0.210 & 0.266 & 0.252 & 0.303 & 0.234 & 0.278 & 0.249 & 0.294 & 0.282 & 0.337 \\
  & 360 & \textbf{0.466} & \textbf{0.423} & \underline{0.521} & \underline{0.451} & 0.600 & 0.475 & 0.539 & 0.501 & 0.601 & 0.498 & 0.531 & 0.508 & 0.587 & 0.534 & 0.523 & 0.461 & 0.530 & 0.498 & 0.601 & 0.552 \\
\cmidrule(lr){2-22}
  & Avg & \textbf{0.329} & \textbf{0.327} & \underline{0.362} & \underline{0.344} & 0.418 & 0.371 & 0.379 & 0.375 & 0.443 & 0.400 & 0.371 & 0.387 & 0.420 & 0.419 & 0.379 & 0.370 & 0.390 & 0.396 & 0.442 & 0.445 \\
\midrule
\multirow{3}{*}{\datasetrotlabel{PJM}} & 24 & \textbf{0.057} & \textbf{0.143} & \textbf{0.057} & \textbf{0.143} & 0.075 & 0.166 & 0.095 & 0.195 & 0.106 & 0.214 & 0.088 & 0.191 & 0.096 & 0.208 & 0.077 & 0.168 & 0.116 & 0.239 & 0.096 & 0.208 \\
  & 360 & 0.135 & \textbf{0.217} & \textbf{0.130} & \underline{0.218} & 0.140 & 0.231 & 0.133 & 0.219 & 0.177 & 0.279 & 0.135 & 0.254 & 0.177 & 0.285 & \underline{0.131} & 0.220 & 0.149 & 0.279 & 0.164 & 0.278 \\
\cmidrule(lr){2-22}
  & Avg & \underline{0.096} & \textbf{0.180} & \textbf{0.094} & \underline{0.181} & 0.108 & 0.199 & 0.114 & 0.207 & 0.142 & 0.247 & 0.112 & 0.223 & 0.137 & 0.247 & 0.104 & 0.194 & 0.133 & 0.259 & 0.130 & 0.243 \\
\midrule
\multirow{3}{*}{\datasetrotlabel{BE}} & 24 & \textbf{0.357} & \textbf{0.223} & \underline{0.361} & \underline{0.229} & 0.392 & 0.253 & 0.426 & 0.272 & 0.426 & 0.285 & 0.391 & 0.259 & 0.471 & 0.339 & 0.411 & 0.256 & 0.452 & 0.326 & 0.451 & 0.310 \\
  & 360 & 0.486 & \underline{0.323} & \underline{0.485} & 0.330 & 0.512 & 0.327 & \textbf{0.482} & \textbf{0.310} & 0.571 & 0.364 & 0.568 & 0.416 & 0.646 & 0.487 & 0.579 & 0.410 & 0.702 & 0.538 & 0.600 & 0.442 \\
\cmidrule(lr){2-22}
  & Avg & \textbf{0.421} & \textbf{0.273} & \underline{0.423} & \underline{0.280} & 0.452 & 0.290 & 0.454 & 0.291 & 0.499 & 0.325 & 0.480 & 0.338 & 0.559 & 0.413 & 0.495 & 0.333 & 0.577 & 0.432 & 0.526 & 0.376 \\
\midrule
\multirow{3}{*}{\datasetrotlabel{FR}} & 24 & \textbf{0.322} & \textbf{0.169} & \underline{0.355} & \underline{0.171} & 0.366 & 0.208 & 0.543 & 0.253 & 0.418 & 0.255 & 0.390 & 0.226 & 0.459 & 0.348 & 0.424 & 0.235 & 0.518 & 0.368 & 0.422 & 0.265 \\
  & 360 & \underline{0.466} & \underline{0.266} & 0.473 & 0.268 & 0.489 & 0.273 & \textbf{0.465} & \textbf{0.261} & 0.551 & 0.308 & 0.575 & 0.370 & 0.648 & 0.468 & 0.556 & 0.350 & 0.658 & 0.452 & 0.572 & 0.362 \\
\cmidrule(lr){2-22}
  & Avg & \textbf{0.394} & \textbf{0.218} & \underline{0.414} & \underline{0.220} & 0.428 & 0.241 & 0.504 & 0.257 & 0.485 & 0.282 & 0.483 & 0.298 & 0.554 & 0.408 & 0.490 & 0.293 & 0.588 & 0.410 & 0.497 & 0.314 \\
\midrule
\multirow{3}{*}{\datasetrotlabel{DE}} & 24 & \textbf{0.264} & \textbf{0.318} & \underline{0.277} & \underline{0.322} & 0.339 & 0.362 & 0.380 & 0.383 & 0.367 & 0.383 & 0.387 & 0.396 & 0.394 & 0.407 & 0.399 & 0.394 & 0.413 & 0.412 & 0.423 & 0.426 \\
  & 360 & \textbf{0.434} & \textbf{0.406} & \underline{0.462} & \underline{0.418} & 0.610 & 0.474 & 0.599 & 0.509 & 0.630 & 0.511 & 0.583 & 0.507 & 0.551 & 0.474 & 0.550 & 0.472 & 0.589 & 0.498 & 0.573 & 0.487 \\
\cmidrule(lr){2-22}
  & Avg & \textbf{0.349} & \textbf{0.362} & \underline{0.370} & \underline{0.370} & 0.475 & 0.418 & 0.489 & 0.446 & 0.499 & 0.447 & 0.485 & 0.452 & 0.473 & 0.441 & 0.475 & 0.433 & 0.501 & 0.455 & 0.498 & 0.457 \\
\midrule
\multirow{3}{*}{\datasetrotlabel{Energy}} & 24 & \textbf{0.062} & \textbf{0.193} & \underline{0.079} & \underline{0.215} & 0.122 & 0.273 & 0.093 & 0.235 & 0.103 & 0.248 & 0.241 & 0.418 & 0.138 & 0.306 & 0.092 & 0.240 & 0.239 & 0.390 & 0.085 & 0.230 \\
  & 360 & \textbf{0.164} & \textbf{0.315} & 0.169 & \underline{0.320} & 0.204 & 0.357 & \underline{0.167} & 0.331 & 0.202 & 0.355 & 0.237 & 0.385 & 0.328 & 0.472 & 0.204 & 0.367 & 0.214 & 0.363 & 0.263 & 0.416 \\
\cmidrule(lr){2-22}
  & Avg & \textbf{0.113} & \textbf{0.254} & \underline{0.124} & \underline{0.268} & 0.163 & 0.315 & 0.130 & 0.283 & 0.153 & 0.302 & 0.239 & 0.402 & 0.233 & 0.389 & 0.148 & 0.304 & 0.227 & 0.377 & 0.174 & 0.323 \\
\midrule
\multirow{3}{*}{\zerowidthrotlabel{Sdwpfm1}} & 24 & \textbf{0.336} & \textbf{0.381} & \underline{0.351} & \underline{0.400} & 0.558 & 0.533 & 0.366 & 0.421 & 0.474 & 0.488 & 0.355 & 0.473 & 0.364 & 0.445 & 0.669 & 0.580 & 0.374 & 0.454 & 0.417 & 0.501 \\
  & 360 & \textbf{0.341} & \textbf{0.394} & 0.495 & \underline{0.522} & 0.845 & 0.684 & 0.597 & 0.528 & 0.492 & 0.526 & 0.497 & 0.532 & 0.510 & 0.535 & 0.592 & 0.556 & 0.497 & 0.550 & \underline{0.480} & 0.562 \\
\cmidrule(lr){2-22}
  & Avg & \textbf{0.339} & \textbf{0.387} & \underline{0.423} & \underline{0.461} & 0.702 & 0.609 & 0.482 & 0.474 & 0.483 & 0.507 & 0.426 & 0.503 & 0.437 & 0.490 & 0.631 & 0.568 & 0.436 & 0.502 & 0.449 & 0.532 \\
\midrule
\multirow{3}{*}{\zerowidthrotlabel{Sdwpfm2}} & 24 & \textbf{0.352} & \textbf{0.407} & \underline{0.372} & \underline{0.414} & 0.627 & 0.570 & 0.411 & 0.458 & 0.461 & 0.492 & 0.477 & 0.536 & 0.394 & 0.462 & 0.508 & 0.478 & 0.418 & 0.492 & 0.459 & 0.530 \\
  & 360 & \textbf{0.383} & \textbf{0.452} & 0.583 & 0.556 & 0.978 & 0.736 & 0.541 & 0.519 & \underline{0.511} & 0.540 & 0.589 & 0.611 & 0.587 & 0.563 & 0.523 & \underline{0.513} & 0.602 & 0.603 & 0.589 & 0.630 \\
\cmidrule(lr){2-22}
  & Avg & \textbf{0.368} & \textbf{0.430} & 0.478 & \underline{0.485} & 0.803 & 0.653 & \underline{0.476} & 0.488 & 0.486 & 0.516 & 0.533 & 0.574 & 0.491 & 0.513 & 0.516 & 0.496 & 0.510 & 0.548 & 0.524 & 0.580 \\
\midrule
\multirow{3}{*}{\zerowidthrotlabel{Sdwpfh1}} & 24 & \textbf{0.338} & \textbf{0.398} & 0.408 & \underline{0.438} & 0.651 & 0.587 & \underline{0.401} & 0.460 & 0.434 & 0.489 & 0.548 & 0.585 & 0.576 & 0.627 & 0.524 & 0.505 & 0.422 & 0.505 & 0.557 & 0.613 \\
  & 360 & \textbf{0.355} & \textbf{0.417} & 0.489 & 0.534 & 0.841 & 0.700 & 0.557 & 0.523 & \underline{0.472} & 0.527 & 0.566 & 0.601 & 0.497 & 0.569 & \underline{0.472} & \underline{0.504} & 0.513 & 0.548 & 0.600 & 0.635 \\
\cmidrule(lr){2-22}
  & Avg & \textbf{0.346} & \textbf{0.407} & \underline{0.449} & \underline{0.486} & 0.746 & 0.644 & 0.479 & 0.491 & 0.453 & 0.508 & 0.557 & 0.593 & 0.537 & 0.598 & 0.498 & 0.505 & 0.468 & 0.527 & 0.579 & 0.624 \\
\midrule
\multirow{3}{*}{\zerowidthrotlabel{Sdwpfh2}} & 24 & \textbf{0.397} & \textbf{0.439} & \underline{0.438} & \underline{0.465} & 0.820 & 0.677 & 0.474 & 0.493 & 0.579 & 0.553 & 0.468 & 0.540 & 0.473 & 0.533 & 0.640 & 0.554 & 0.457 & 0.527 & 0.633 & 0.653 \\
  & 360 & \textbf{0.390} & \textbf{0.458} & 0.608 & 0.595 & 0.962 & 0.761 & 0.657 & 0.549 & 0.619 & 0.614 & 0.608 & 0.609 & \underline{0.569} & 0.628 & 0.579 & \underline{0.547} & 0.641 & 0.632 & 0.704 & 0.674 \\
\cmidrule(lr){2-22}
  & Avg & \textbf{0.393} & \textbf{0.449} & 0.523 & 0.530 & 0.891 & 0.719 & 0.566 & \underline{0.521} & 0.599 & 0.584 & 0.538 & 0.575 & \underline{0.521} & 0.581 & 0.610 & 0.551 & 0.549 & 0.580 & 0.669 & 0.664 \\
\midrule
\multirow{3}{*}{\zerowidthrotlabel{Colbun}} & 10 & \textbf{0.035} & \textbf{0.069} & \underline{0.061} & \underline{0.094} & 0.113 & 0.172 & 0.092 & 0.135 & 0.089 & 0.131 & 0.071 & 0.102 & 0.071 & 0.121 & 0.090 & 0.104 & 0.062 & 0.122 & 0.069 & 0.151 \\
  & 30 & \textbf{0.119} & \textbf{0.186} & \underline{0.135} & \underline{0.215} & 0.176 & 0.299 & 0.383 & 0.460 & 0.240 & 0.322 & 0.182 & 0.288 & 0.275 & 0.370 & 0.217 & 0.315 & 0.417 & 0.496 & 0.245 & 0.285 \\
\cmidrule(lr){2-22}
  & Avg & \textbf{0.077} & \textbf{0.128} & \underline{0.098} & \underline{0.155} & 0.145 & 0.236 & 0.238 & 0.297 & 0.165 & 0.227 & 0.127 & 0.195 & 0.173 & 0.246 & 0.154 & 0.210 & 0.240 & 0.309 & 0.157 & 0.218 \\
\midrule
\multirow{3}{*}{\datasetrotlabel{Rapel}} & 10 & \textbf{0.134} & \textbf{0.184} & \underline{0.151} & \underline{0.203} & 0.301 & 0.308 & 0.201 & 0.253 & 0.228 & 0.271 & 0.163 & 0.209 & 0.181 & 0.227 & 0.161 & 0.216 & 0.163 & 0.218 & 0.184 & 0.239 \\
  & 30 & \textbf{0.269} & \textbf{0.368} & \underline{0.309} & \underline{0.408} & 0.387 & 0.416 & 0.409 & 0.414 & 0.411 & 0.432 & 0.340 & 0.417 & 0.333 & 0.416 & 0.505 & 0.546 & 0.374 & 0.445 & 0.316 & 0.410 \\
\cmidrule(lr){2-22}
  & Avg & \textbf{0.202} & \textbf{0.276} & \underline{0.230} & \underline{0.306} & 0.344 & 0.362 & 0.305 & 0.333 & 0.320 & 0.352 & 0.252 & 0.313 & 0.257 & 0.322 & 0.333 & 0.381 & 0.269 & 0.332 & 0.250 & 0.325 \\
\bottomrule
\end{tabular*}
}

\end{minipage}
\par\vspace{6pt}
]

\begin{figure}[!t]
    \centering
    \includegraphics[width=\linewidth]{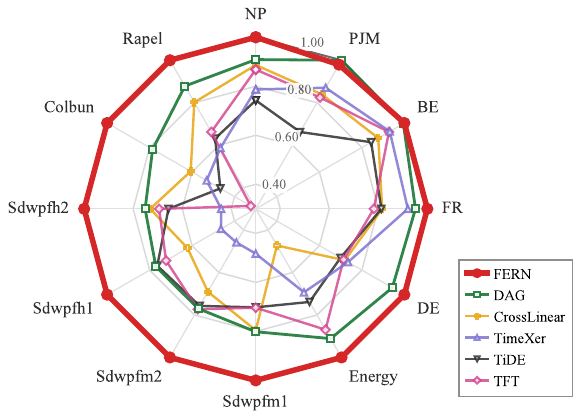}
    \caption{Normalized MSE scores for six models. For each dataset, we divide the lowest mean MSE by each model's mean MSE across the two horizons; higher is better.}
    \label{fig:fern-radar}
\end{figure}

Figure~\ref{fig:fern-radar} gives a compact six-model overview.

\subsection{Lookback and Parameter Sensitivity}
\label{app:parameter-sensitivity}

\begin{figure}[!t]
    \centering
    \includegraphics[width=\linewidth]{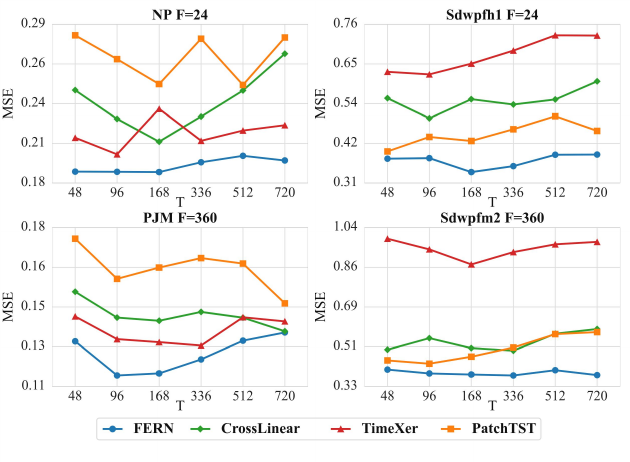}
    \caption{Effect of lookback length $T$ on MSE. The top row shows NP and Sdwpfh1 at $F=24$. The bottom row shows PJM and Sdwpfm2 at $F=360$.}
    \label{fig:lookback-window}
\end{figure}

\noindent\textbf{Lookback length.} Figure~\ref{fig:lookback-window} shows how MSE varies with $T\in\{48,96,168,336,512,720\}$. For this sweep, we ran FERN, CrossLinear, TimeXer, and PatchTST locally under the same protocol. Both target context and scale statistics depend on $T$. FERN ranks first in all 24 settings before rounding. Its MSE varies little on NP and Sdwpfm2 and is lowest at $T=168$ on Sdwpfh1 and $T=96$ on PJM. On PJM, FERN leads TimeXer at $T=96$ (0.115 vs.\ 0.132), and narrowly outperforms CrossLinear at \mbox{$T=720$ (0.13476 vs.\ 0.13532)}.

\begin{figure*}[!t]
    \centering
    \includegraphics[width=\textwidth]{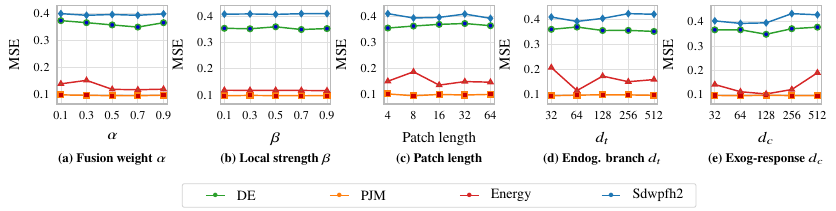}
    \caption{Parameter sensitivity of FERN on DE, PJM, Energy, and Sdwpfh2. Each curve averages MSE over $F=24$ and $F=360$. Panels (a)--(e) vary the Stage I fusion weight $\alpha$, local response strength $\beta$, patch length, endogenous-branch dimension $d_t$, and exogenous-response dimension $d_c$, respectively. Panels (d) and (e) also test a width of 32, below the minimum in Table~\ref{tab:hyperparams}.}
\label{fig:param-sensitivity}
\end{figure*}

\noindent\textbf{Model parameters.} Figure~\ref{fig:param-sensitivity} shows that $\alpha\in\{0.5,0.7\}$ achieves the lowest or near-lowest MSE across all four datasets, whereas MSE varies little across the tested $\beta$ values (especially $\beta\in\{0.3,0.5,0.7,0.9\}$). Patch lengths of 16 to 64 avoid the spike at patch length 8 on Energy and remain steady across the four tasks. Preferred $d_t$ varies by dataset, while $d_c\in\{64,128\}$ yields the lowest errors (larger widths raise MSE on Energy and Sdwpfh2).

\subsection{Input Corruption Stress Test}
\label{app:input-corruption-stress-test}
To assess how FERN uses each input, we replace target history or future covariates at test time after training-set standardization. ``Zeros'' sets the chosen sequence to zero; ``Random'' samples uniformly from $[0,1)$ (seed 2021). Replacing future covariates modifies the shared forecast window before both stages while leaving historical scale statistics fixed; replacing target history also alters its \mbox{sample statistics}~(\mbox{Table}~\ref{tab:robustness}).

\begin{table*}[!t]
\caption{Input Corruption Stress Test. ``Zeros'' and ``Random'' denote the replacement strategy applied to the corresponding sequence in the normalized input space. Each dataset entry averages its two forecasting horizons, and Avg averages unrounded dataset scores across the five datasets.}
\label{tab:robustness}
\centering
{\small
\setlength{\tabcolsep}{2.2pt}
\renewcommand{\arraystretch}{1.16}
\newcommand{\robv}{\hspace{2pt}\vrule width 0.35pt\hspace{2pt}}
\begin{tabular}{@{}C{2.00cm}!{\robv}C{1.20cm}!{\robv}*{5}{C{0.76cm}C{0.76cm}!{\robv}}C{0.76cm}C{0.76cm}@{}}
\toprule
Input source & Strategy & \multicolumn{2}{c!{\robv}}{NP} & \multicolumn{2}{c!{\robv}}{Colbun} & \multicolumn{2}{c!{\robv}}{Energy} & \multicolumn{2}{c!{\robv}}{Sdwpfh2} & \multicolumn{2}{c!{\robv}}{Sdwpfm1} & \multicolumn{2}{c}{Avg} \\
\cmidrule(lr){3-4}\cmidrule(lr){5-6}\cmidrule(lr){7-8}\cmidrule(lr){9-10}\cmidrule(lr){11-12}\cmidrule(lr){13-14}
\multicolumn{2}{c!{\robv}}{Metrics} & MSE & MAE & MSE & MAE & MSE & MAE & MSE & MAE & MSE & MAE & MSE & MAE \\
\midrule
\multirow{2}{*}{History Endog.} & Zeros & 2.693 & 1.327 & 1.347 & 1.027 & 0.739 & 0.732 & 0.471 & 0.503 & 0.475 & 0.507 & 1.145 & 0.819 \\
 & Random & 1.835 & 1.097 & 0.804 & 0.772 & 0.408 & 0.512 & 0.436 & 0.508 & 0.471 & 0.529 & 0.791 & 0.684 \\
\midrule
\multirow{2}{*}{Future Exog.} & Zeros & 0.620 & 0.484 & 0.116 & 0.159 & 0.338 & 0.474 & 0.949 & 0.793 & 0.810 & 0.736 & 0.566 & 0.529 \\
 & Random & 0.616 & 0.490 & 0.105 & 0.157 & 0.480 & 0.556 & 1.004 & 0.844 & 0.778 & 0.711 & 0.596 & 0.552 \\
\midrule
\multicolumn{2}{c!{\robv}}{FERN} & \textbf{0.329} & \textbf{0.327} & \textbf{0.077} & \textbf{0.128} & \textbf{0.113} & \textbf{0.254} & \textbf{0.393} & \textbf{0.449} & \textbf{0.339} & \textbf{0.387} & \textbf{0.250} & \textbf{0.309} \\
\bottomrule
\end{tabular}
}

\end{table*}

Replacing either input with zeros or random values raises mean MSE and MAE across the five datasets. On NP and Colbun, both errors rise more when the target history is replaced. On the two wind power datasets, Sdwpfh2 and Sdwpfm1, both errors rise more when the future weather inputs are replaced. On Energy, the dominant input depends on the corruption strategy: setting the target history to zero causes a larger error increase than setting future covariates to zero, whereas replacing future covariates has the larger effect under random values.

\subsection{Average Rank and Significance}
\label{app:rank-significance}

We use the three-decimal horizon scores in Table~\ref{tab:full-results} for both average ranks \cite{demsar2006comparisons} and paired tests. For each of the 24 dataset--horizon pairs, we rank the ten models separately by MSE and MAE in ascending order, assigning average ranks to ties. FERN has the best average rank on both metrics (Table~\ref{tab:avg-rank}).

\begin{table}[!htbp]
\caption{Average rank across 24 dataset--horizon settings; lower values are better.}
\label{tab:avg-rank}
\centering
{\small
\setlength{\tabcolsep}{6pt}
\renewcommand{\arraystretch}{1.12}
\begin{tabular}{C{2.1cm} C{1.8cm} C{1.8cm}}
\toprule
Models & \multicolumn{2}{c}{Avg. Rank} \\
\cmidrule(lr){2-3}
Metrics & MSE & MAE \\
\midrule
FERN & 1.29 & 1.10 \\
DAG & 2.46 & 2.44 \\
CrossLinear & 5.58 & 6.31 \\
xPatch & 5.67 & 5.23 \\
TFT & 5.69 & 4.48 \\
TiDE & 6.50 & 6.33 \\
Amplifier & 6.73 & 7.40 \\
PatchTST & 6.96 & 7.46 \\
DLinear & 6.98 & 7.73 \\
TimeXer & 7.15 & 6.52 \\
\bottomrule
\end{tabular}
}

\end{table}

For paired significance tests against DAG, we first average the two horizons within each dataset without further rounding, forming 12 dataset pairs. We apply a two-sided Wilcoxon signed-rank test~\cite{wilcoxon1945ranking} and a one-sided sign test~\cite{dixon1946sign} (alternative: FERN achieves lower error more often than DAG). For the exact Wilcoxon test, we assign average ranks to tied absolute differences and enumerate all sign assignments; the sign test excludes zero differences (Table~\ref{tab:significance}).

\begin{table}[!htbp]
\caption{Paired significance tests between FERN and DAG over 12 dataset averages, each averaging two horizons. W/T/L denotes FERN's wins/ties/losses against DAG; Effective $n$ is the number of non-tied pairs used in both tests.}
\label{tab:significance}
\centering
{\footnotesize
\setlength{\tabcolsep}{0pt}
\renewcommand{\arraystretch}{1.12}
\begin{tabular*}{\linewidth}{@{\extracolsep{\fill}}cccccc@{}}
\toprule
Metric & Pairs & $n$ & W/T/L & Wilcoxon $p$ & Sign $p$ \\
\midrule
MSE & 12 & 12 & 11/0/1 & 1.46e-03 & 3.17e-03 \\
MAE & 12 & 12 & 12/0/0 & 4.88e-04 & 2.44e-04 \\
\bottomrule
\end{tabular*}
}

\end{table}

\subsection{Multi-Seed Stability}
\label{app:multi-seed-stability}

\begin{table}[!htbp]
\caption{Multi-seed stability (mean $\pm$ sample standard deviation) from reproduced runs over seeds 2021, 2022, and 2023; lower values are better.}
\label{tab:seed-stability}
\centering
{\footnotesize
\setlength{\tabcolsep}{1pt}
\renewcommand{\arraystretch}{1.12}
\begin{tabular*}{\columnwidth}{@{\extracolsep{\fill}}llccc@{}}
\toprule
Dataset & Horz. & Model & MSE & MAE \\
\midrule
NP & 360 & FERN & 0.493 $\pm$ 0.026 & 0.443 $\pm$ 0.018 \\
NP & 360 & DAG & 0.549 $\pm$ 0.018 & 0.466 $\pm$ 0.011 \\
DE & 360 & FERN & 0.443 $\pm$ 0.010 & 0.411 $\pm$ 0.008 \\
DE & 360 & DAG & 0.481 $\pm$ 0.027 & 0.424 $\pm$ 0.009 \\
Energy & 360 & FERN & 0.184 $\pm$ 0.018 & 0.335 $\pm$ 0.018 \\
Energy & 360 & DAG & 0.234 $\pm$ 0.099 & 0.376 $\pm$ 0.084 \\
Sdwpfh2 & 360 & FERN & 0.394 $\pm$ 0.007 & 0.449 $\pm$ 0.008 \\
Sdwpfh2 & 360 & DAG & 0.672 $\pm$ 0.075 & 0.629 $\pm$ 0.040 \\
Colbun & 30 & FERN & 0.124 $\pm$ 0.015 & 0.205 $\pm$ 0.022 \\
Colbun & 30 & DAG & 0.142 $\pm$ 0.019 & 0.217 $\pm$ 0.028 \\
\bottomrule
\end{tabular*}
}

\end{table}
To assess sensitivity to random seeds, we run FERN and DAG on five representative dataset--horizon tasks under three seeds: 2021, 2022, and 2023. Table~\ref{tab:seed-stability} reports the mean and sample standard deviation from these reproduced runs, while the main comparison table keeps the originally reported single-run DAG results. Except for this experiment, FERN results in the main text and the rest of the appendix are from a single run with seed 2021. FERN achieves lower mean MSE and MAE than DAG on all five tasks, and smaller sample standard deviations for both metrics on four of the five (most notably on Energy and Sdwpfh2), whereas DAG shows lower variation across seeds on NP at 360 steps.
\begin{figure*}[!t]
    \centering
    \includegraphics[width=\textwidth]{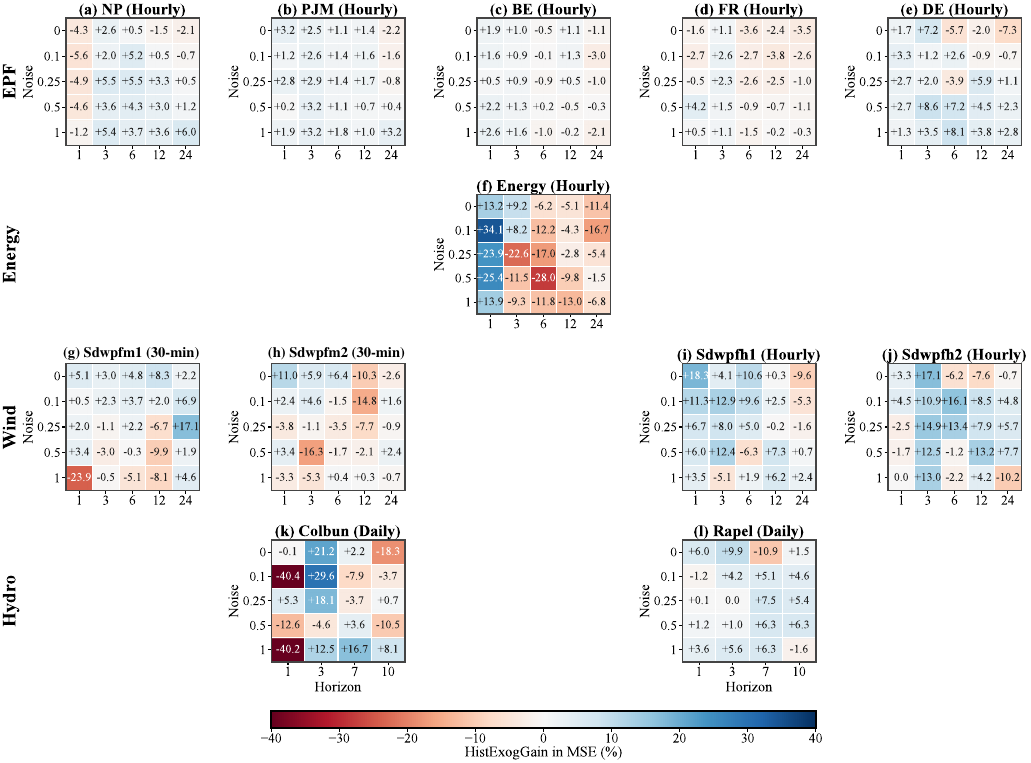}
    \caption{Reliability--horizon boundary of historical-exogenous marginal value across 12 datasets. Positive values indicate that FERN+HistExog lowers MSE relative to FERN, whereas negative values favor selective conditioning. Colors are clipped to $[-40,40]$, and cell labels show unclipped values rounded to one decimal place.}
    \label{fig:horizon-boundary}
\end{figure*}

\subsection{Reliability--Horizon Boundary of~Selective~Conditioning}
\label{app:horizon-boundary}
We extend Section~\ref{sec:history-gain} to five noise levels, varying the forecast horizon and added future-covariate noise while fixing lookbacks at 60 steps for hydropower and 168 otherwise. Each noise level covers the same 34 ultra-short and 24 longer settings as Figure~\ref{fig:history-gain}, up to 10 steps for hydropower and 24 otherwise.

Across all splits, we add zero-mean independent Gaussian noise with $\sigma_{\mathrm{noise}}\in\{0,0.1,0.25,0.5,1\}$ to training-standardized future covariates; GL-FER and Stage~II receive the same perturbed window on their respective scales while historical statistics stay fixed.

Figure~\ref{fig:horizon-boundary} reports the relative MSE reduction,
\[
\mathrm{HistExogGain}=\left(1-\frac{\mathrm{MSE}_{\mathrm{FERN+HistExog}}}{\mathrm{MSE}_{\mathrm{FERN}}}\right)\times100\%,
\]
where positive values favor encoding past covariates. Without added noise, NP and FR are the only datasets with negative mean gains in both horizon groups, though values are closer to zero at ultra-short horizons. At longer horizons, the mean gain from history encoding rises from $-3.40\%$ at $\sigma_{\mathrm{noise}}=0$ to $+1.05\%$ at $\sigma_{\mathrm{noise}}=0.5$ and $+1.07\%$ at $\sigma_{\mathrm{noise}}=1$ (e.g., DE at $F=24$ flips from $-7.3\%$ to $+2.8\%$). The share of settings with positive gains rises from 7/24 to 15/24, then falls to 14/24. Across the 34 ultra-short settings, however, the mean gain falls from $+4.22\%$ (26/34) to $-0.63\%$ (20/34) at $\sigma_{\mathrm{noise}}=1$. Overall, gains do not rise monotonically with noise and remain task- and horizon-dependent: Energy stays positive at $F=1$ ($+13.2\%$ to $+34.1\%$) and negative at $F=24$ ($-16.7\%$ to $-1.5\%$) across all five noise levels, Colbun swings widely ($-40.4\%$ to $+29.6\%$), and PJM and BE stay near zero.

\subsection{Retained-Statistics Alignment in GL-FER}
\label{app:glfer-retained-stats-alignment}

\begin{table*}[!t]
\caption{Ablation of retained-statistics alignment in GL-FER on five representative datasets and two forecasting horizons. Only the forecast-window exogenous representation used by GL-FER is changed, while the Stage-II residual-calibration path remains unchanged. Dataset-level Avg rows average the two horizons within each dataset, and the final Average row averages all ten dataset--horizon settings; lower MSE and MAE are better.}
\label{tab:retained-stats-alignment}
\centering
{\small
\setlength{\tabcolsep}{0pt}
\renewcommand{\arraystretch}{1.10}
\begin{tabular*}{\textwidth}{@{\extracolsep{\fill}}cc*{8}{c}@{}}
\toprule
\multicolumn{2}{c}{Models} &
\multicolumn{2}{c}{w/o Align.} &
\multicolumn{2}{c}{w/o Tgt. Scale} &
\multicolumn{2}{c}{Global Stats} &
\multicolumn{2}{c}{FERN} \\
\cmidrule(lr){3-4}\cmidrule(lr){5-6}\cmidrule(lr){7-8}\cmidrule(l){9-10}
\multicolumn{2}{c}{Metrics} & MSE & MAE & MSE & MAE & MSE & MAE & MSE & MAE \\
\midrule
\multirow{3}{*}{\rotatebox[origin=c]{90}{NP}} & 24 & 0.199 & 0.228 & 0.199 & 0.229 & 0.196 & 0.228 & 0.191 & 0.231 \\
& 360 & 0.445 & 0.404 & 0.482 & 0.426 & 0.521 & 0.458 & 0.466 & 0.423 \\
& Avg & 0.322 & 0.316 & 0.341 & 0.327 & 0.359 & 0.343 & 0.329 & 0.327 \\
\midrule
\multirow{3}{*}{\rotatebox[origin=c]{90}{Energy}} & 24 & 0.172 & 0.342 & 0.109 & 0.269 & 0.114 & 0.271 & 0.062 & 0.193 \\
& 360 & 0.189 & 0.339 & 0.262 & 0.402 & 0.350 & 0.475 & 0.164 & 0.315 \\
& Avg & 0.181 & 0.341 & 0.186 & 0.335 & 0.232 & 0.373 & 0.113 & 0.254 \\
\midrule
\multirow{3}{*}{\rotatebox[origin=c]{90}{Sdwpfh2}} & 24 & 0.410 & 0.467 & 0.408 & 0.446 & 0.392 & 0.453 & 0.397 & 0.439 \\
& 360 & 0.395 & 0.451 & 0.400 & 0.460 & 0.398 & 0.452 & 0.390 & 0.458 \\
& Avg & 0.402 & 0.459 & 0.404 & 0.453 & 0.395 & 0.453 & 0.393 & 0.449 \\
\midrule
\multirow{3}{*}{\rotatebox[origin=c]{90}{Colbun}} & 10 & 0.041 & 0.078 & 0.039 & 0.080 & 0.041 & 0.084 & 0.035 & 0.069 \\
& 30 & 0.126 & 0.188 & 0.107 & 0.172 & 0.123 & 0.187 & 0.119 & 0.186 \\
& Avg & 0.084 & 0.133 & 0.073 & 0.126 & 0.082 & 0.135 & 0.077 & 0.128 \\
\midrule
\multirow{3}{*}{\rotatebox[origin=c]{90}{Rapel}} & 10 & 0.138 & 0.210 & 0.140 & 0.209 & 0.139 & 0.200 & 0.134 & 0.184 \\
& 30 & 0.362 & 0.443 & 0.327 & 0.405 & 0.367 & 0.426 & 0.269 & 0.368 \\
& Avg & 0.250 & 0.327 & 0.233 & 0.307 & 0.253 & 0.313 & 0.202 & 0.276 \\
\midrule
\multicolumn{2}{c}{Average} & 0.248 & 0.315 & 0.247 & 0.310 & 0.264 & 0.323 & \textbf{0.223} & \textbf{0.287} \\
\bottomrule
\end{tabular*}
}

\end{table*}

We isolate GL-FER's forecast-window exogenous representation while keeping the remaining FERN architecture, task-specific hyperparameters, and Stage-II residual-calibration path unchanged. Following the column order in Table~\ref{tab:retained-stats-alignment}, \textit{w/o Alignment} removes both sample-level exogenous normalization and target rescaling, feeding the training-set-standardized future exogenous variables directly; \textit{w/o Target Rescaling} applies sample-level historical-exogenous normalization without mapping back to the target scale; and \textit{Global-Stat Alignment} replaces sample-level covariate statistics with fixed training-split statistics while \mbox{retaining target rescaling}.

Table~\ref{tab:retained-stats-alignment} reports averages computed from unrounded scores. Across the ten settings, \textit{w/o Alignment}, \textit{w/o Target Rescaling}, and \textit{Global-Stat Alignment} raise mean MSE relative to FERN by 11.3\%, 11.1\%, and 18.7\%, and mean MAE by 9.9\%, 8.1\%, and 12.8\%, respectively. Each variant increases MSE in 9 of 10 settings, and increases MAE in 7 of 10 settings for \textit{w/o Alignment} and 8 of 10 for the \mbox{other two variants}.

\FloatBarrier

\subsection{Comparison with GCGNet and DAG}
\label{app:gcgnet}

Table~\ref{tab:gcgnet-comparison} compares FERN with DAG and GCGNet~\cite{gcgnet2026} on the same 12 datasets and two-horizon settings. GCGNet values are taken from its published main comparison; DAG uses the reported benchmark results from Table~\ref{tab:main-results}. FERN achieves the lowest overall mean MSE and MAE among the three methods and outperforms GCGNet on 11 of 12 dataset averages for each metric; the sole exceptions are MSE on PJM and MAE on Rapel.

\begin{table}[H]
\caption{Comparison with DAG and GCGNet. Each dataset row averages its two forecasting horizons, and Average gives equal weight to the 12 datasets; FERN averages are computed from unrounded scores. Best and tied-best displayed values are bold.}
\label{tab:gcgnet-comparison}
\centering\footnotesize
\setlength{\tabcolsep}{1.9pt}
\begin{tabular}{lrrrrrr}
\toprule
& \multicolumn{2}{c}{FERN} & \multicolumn{2}{c}{DAG} & \multicolumn{2}{c}{GCGNet}\\
\cmidrule(lr){2-3}\cmidrule(lr){4-5}\cmidrule(lr){6-7}
Dataset & MSE & MAE & MSE & MAE & MSE & MAE\\
\midrule
NP & \textbf{0.329} & \textbf{0.327} & 0.362 & 0.344 & 0.346 & 0.337 \\
PJM & 0.096 & \textbf{0.180} & 0.094 & 0.181 & \textbf{0.093} & 0.186 \\
BE & \textbf{0.421} & \textbf{0.273} & 0.423 & 0.280 & 0.423 & 0.287 \\
FR & \textbf{0.394} & \textbf{0.218} & 0.414 & 0.220 & 0.405 & 0.230 \\
DE & \textbf{0.349} & \textbf{0.362} & 0.370 & 0.370 & 0.387 & 0.387 \\
Energy & \textbf{0.113} & \textbf{0.254} & 0.124 & 0.268 & 0.122 & 0.262 \\
Sdwpfm1 & \textbf{0.339} & \textbf{0.387} & 0.423 & 0.461 & 0.416 & 0.449 \\
Sdwpfm2 & \textbf{0.368} & \textbf{0.430} & 0.478 & 0.485 & 0.458 & 0.479 \\
Sdwpfh1 & \textbf{0.346} & \textbf{0.407} & 0.449 & 0.486 & 0.414 & 0.468 \\
Sdwpfh2 & \textbf{0.393} & \textbf{0.449} & 0.523 & 0.530 & 0.472 & 0.501 \\
Colbun & \textbf{0.077} & \textbf{0.128} & 0.098 & 0.155 & 0.098 & 0.154 \\
Rapel & \textbf{0.202} & 0.276 & 0.230 & 0.306 & 0.212 & \textbf{0.259} \\
\midrule
Average & \textbf{0.285} & \textbf{0.308} & 0.332 & 0.341 & 0.321 & 0.333 \\
\bottomrule
\end{tabular}
\end{table}

\subsection{Qualitative Forecast Visualization}
\label{app:visualization}

\begin{figure*}[!t]
    \centering
    \includegraphics[width=0.82\textwidth]{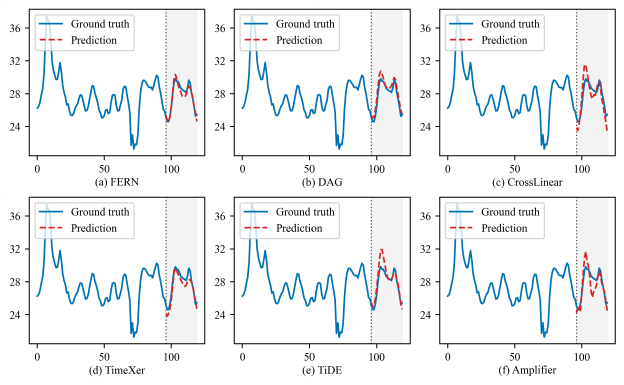}
    \caption{Forecast visualization on a selected NP test window for the compared models. Blue solid: ground truth; red dashed: prediction; vertical dotted: forecast boundary.}
\label{fig:visualization}
    \end{figure*}

\begin{figure*}[!t]
\centering
\includegraphics[width=0.82\textwidth]{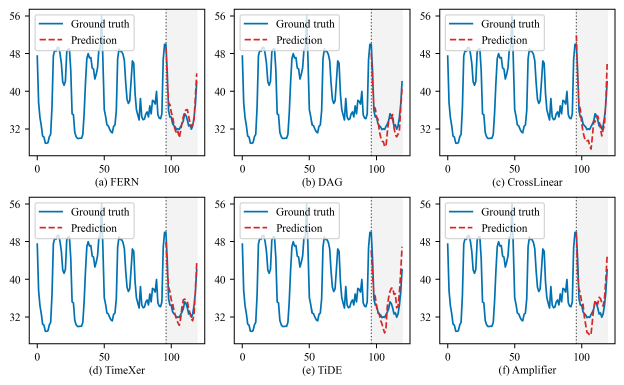}
    \caption{Forecast visualization on a selected DE test window for the compared models. Blue solid: ground truth; red dashed: prediction; vertical dotted: forecast boundary.}
\label{fig:visualization-de}
\end{figure*}

Figures~\ref{fig:visualization} and~\ref{fig:visualization-de} visualize forecasts for six models on selected NP and DE test windows under the same evaluation protocol, displaying the last 96 of the 168 historical steps and the 24-step forecast on the original target scale. In these examples, FERN tracks the late decline on NP and the rebound on DE.

\clearpage
\makeatletter
\global\@colroom\textheight
\global\vsize\textheight
\makeatother
\section{Selective Sufficiency under~Conditional~Redundancy}
\label{app:theoretical-justification}

We characterize when a predictor using $(A,B,S(C))$ attains the Bayes-optimal population risk of a full-input predictor over all measurable functions, whereas the main paper and Appendix~\ref{app:additional-results} evaluate fitted models. We assume $\mathbb{E}\|Y\|_2^2<\infty$ for squared loss and $\mathbb{E}\|Y\|_1<\infty$ for $\ell_1$ loss.

Let $A=X^{endo}$, $B=Y^{exo}$, $C=X^{exo}$, and $Y=Y^{endo}$, with $S(C)=\{\mu^{exo}(C),\sigma^{exo}(C)\}$. Full-input predictors use $(A,B,C)$, while FERN retains $(A,B,S(C))$: Stage~II takes $B$, and GL-FER uses $B$ aligned with $S(C)$. To analyze the exact case of Eq.~\eqref{eq:conditional-redundancy-hypothesis}, we use conditional independence notation~\cite{dawid1979conditional} and assume
\begin{equation}
\label{app:eq:conditional-redundancy}
  Y \perp\!\!\!\perp C \mid (A,B,S(C)),
\end{equation}
corresponding to zero conditional mutual information, $I(Y;C\mid A,B,S(C))=0$~\cite{cover2006elements}, which is equivalent to
\begin{equation}
\label{app:eq:conditional-distribution}
  P(Y\mid A,B,C)=P(Y\mid A,B,S(C)).
\end{equation}

\noindent\textbf{Theorem 1 (Selective Sufficiency under Conditional Redundancy).}
Under Eq.~\eqref{app:eq:conditional-redundancy}, a Bayes-optimal full-input predictor under squared loss can be represented almost surely using only $(A,B,S(C))$:
\begin{equation}
\label{app:eq:bayes-selective}
  f^*(A,B,C)=\mathbb{E}[Y\mid A,B,C]=\mathbb{E}[Y\mid A,B,S(C)].
\end{equation}
It follows that
\begin{equation}
\label{app:eq:population-risk-equality}
  \inf_f \mathbb{E}\|Y-f(A,B,C)\|_2^2
  =
  \inf_g \mathbb{E}\|Y-g(A,B,S(C))\|_2^2,
\end{equation}
where $f$ ranges over measurable full-input predictors and $g$ ranges over measurable predictors using $(A,B,S(C))$.

\noindent\emph{Proof.}
Under squared loss, the Bayes-optimal predictor is the conditional mean~\citep{hastie2009elements}:
\begin{equation}
\label{app:eq:bayes-conditional-mean}
  f^*(A,B,C)=\mathbb{E}[Y\mid A,B,C] \quad \text{a.s.}
\end{equation}
By Eq.~\eqref{app:eq:conditional-distribution}, $P(Y\mid A,B,C)=P(Y\mid A,B,S(C))$, so
\begin{equation}
\label{app:eq:conditional-mean-equivalence}
  \mathbb{E}[Y\mid A,B,C]=\mathbb{E}[Y\mid A,B,S(C)] \quad \text{a.s.}
\end{equation}
The optimal full-input predictor can thus be written as a function of $(A,B,S(C))$ alone. Because $S(C)$ is a deterministic function of $C$, every predictor $g(A,B,S(C))$ is also a full-input predictor, so the two infima coincide.

\newpage
For $\ell_1$ loss, the same argument applies by replacing the conditional mean with a conditional median~\citep{koenker2005quantile}. For vector-valued targets, the result holds component-wise under separable MSE or MAE objectives.

\noindent\textbf{Proposition 2 (Bayes-Risk Gap of Selective Conditioning).}
Without assuming conditional independence, define
\[
\begin{gathered}
\mu_{\mathrm{full}}=\mathbb{E}[Y\mid A,B,C],\\
\mu_{\mathrm{sel}}=\mathbb{E}[Y\mid A,B,S(C)],\\[2pt]
\mathcal{R}_{\mathrm{full}}^*
=
\inf_f \mathbb{E}\|Y-f(A,B,C)\|_2^2,\\
\mathcal{R}_{\mathrm{sel}}^*
=
\inf_g \mathbb{E}\|Y-g(A,B,S(C))\|_2^2.
\end{gathered}
\]
The Bayes-risk gap is
\begin{equation}
\label{app:eq:bayes-risk-gap}
\mathcal{R}_{\mathrm{sel}}^*
-
\mathcal{R}_{\mathrm{full}}^*
=
\mathbb{E}\|\mu_{\mathrm{full}}-\mu_{\mathrm{sel}}\|_2^2
\geq 0.
\end{equation}

\noindent\emph{Proof.}
Let $\mathcal{G}=\sigma(A,B,C)$ and $\mathcal{H}=\sigma(A,B,S(C))$. Since $S(C)$ is a deterministic function of $C$, $\mathcal{H}\subseteq\mathcal{G}$, and the squared-loss Bayes predictors are $\mu_{\mathrm{full}}=\mathbb{E}[Y\mid\mathcal{G}]$ and $\mu_{\mathrm{sel}}=\mathbb{E}[Y\mid\mathcal{H}]$. Because $\mu_{\mathrm{full}}-\mu_{\mathrm{sel}}$ is $\mathcal{G}$-measurable and $\mathbb{E}[Y-\mu_{\mathrm{full}}\mid\mathcal{G}]=0$, the cross term vanishes in expectation, giving the orthogonal decomposition
\begin{equation}
\label{app:eq:orthogonal-risk-decomposition}
\begin{aligned}
\mathbb{E}\|Y-\mu_{\mathrm{sel}}\|_2^2
&=
\mathbb{E}\|Y-\mu_{\mathrm{full}}\|_2^2\\
&\quad+
\mathbb{E}\|\mu_{\mathrm{full}}-\mu_{\mathrm{sel}}\|_2^2 .
\end{aligned}
\end{equation}
Identifying $\mathcal{R}_{\mathrm{sel}}^*$ and $\mathcal{R}_{\mathrm{full}}^*$ yields Eq.~\eqref{app:eq:bayes-risk-gap}. Under squared loss, replacing the full historical exogenous sequence with $S(C)$ therefore incurs a population-risk cost equal to the expected squared discrepancy between the two conditional means. The gap vanishes if and only if $\mu_{\mathrm{full}}=\mu_{\mathrm{sel}}$ almost surely, a strictly weaker condition than the conditional-distribution equality in Theorem~1.

\noindent\textbf{Remark (Stage-II zero initialization).} By Eq.~\eqref{eq:final-prediction}, Stage~II recovers the base forecast whenever $\gamma=0$ or $\mathrm{Res}=0$. Because the residual MLP's output projection is initialized to zero, both forecasts initially coincide.

\FloatBarrier
\end{document}